\documentclass[10pt,twocolumn,letterpaper]{article}

\usepackage{booktabs,amssymb,tabularx,xcolor,colortbl,algorithm,algpseudocode,amsmath}
\usepackage{multirow}
\usepackage[pagenumbers]{cvpr} % To force page numbers, e.g. for an arXiv version

\definecolor{cvprblue}{rgb}{0.21,0.49,0.74}
\usepackage[pagebackref,breaklinks,colorlinks,allcolors=cvprblue]{hyperref}

\def\confName{CVPR}
\def\confYear{2027}

\title{Continual Imitation Learning in World Action Models:\\
Understanding Forgetting Across Modules}

\author{%
  Tianqi Wang\textsuperscript{1}\quad
  Yang Chen\textsuperscript{1}\quad
  Jie Zhang\textsuperscript{2}\quad
  Li Shen\textsuperscript{3}\\
  Dongjie Wang\textsuperscript{4}\quad
  Chuan Guo\textsuperscript{5}\quad
  Jingcai Guo\textsuperscript{1}\thanks{Corresponding author.}\\[0.6em]
  \textsuperscript{1}The Hong Kong Polytechnic University\quad
  \textsuperscript{2}The Hong Kong University of Science and Technology\\
  \textsuperscript{3}Sun Yat-sen University\qquad
  \textsuperscript{4}Northeast Normal University\qquad
  \textsuperscript{5}Meta%
}

\begin{document}
\maketitle
\begin{abstract}
Continual Imitation Learning (CIL) studies how a policy can learn successive tasks while retaining previous skills, yet World Action Models (WAMs) remain susceptible to catastrophic forgetting during sequential adaptation. Replay-free CIL for WAMs remains underexplored. Many WAMs use interconnected modules to interpret observations and instructions, predict future states, and generate actions. Developing replay-free methods for these WAMs requires deciding where to preserve shared knowledge and where to introduce task-specific adaptation, while exploiting their ability to predict future states for CIL. To inform this allocation, we systematically analyze forgetting within individual modules and how it propagates across them. We find that vision-language representations drift and become less distinct across instructions, that both this drift and updates to the action head impair performance on earlier tasks, and that degraded world predictions have little direct effect on action generation. Building on these insights, we propose World-Informed Skill Expansion and Selection (WISES), which uses parameter expansion to learn task-specific skills for context understanding and action generation while sharing a frozen world model. At inference, its two-stage selector retrieves candidate skills using the current instruction and observation, then refines the selection by matching the world model’s predicted changes to the dynamics learned for each candidate. Evaluations across WAM architectures on LIBERO demonstrate effective new task learning and retention of prior performance without any replay.
\end{abstract}    
\section{Introduction}
\label{sec:intro}

World Action Models (WAMs) integrate world prediction into robot policy learning and control~\cite{zhu2025uwm, kim2026cosmos}. As environments and user needs evolve, deployed robots must acquire new capabilities~\cite{thrun1995lifelong}. This motivates Continual Imitation Learning (CIL), in which models learn tasks sequentially from incoming expert demonstrations while retaining previously acquired capabilities~\cite{liu2024tail, roy2025m2distill}. However, adapting to new tasks can disrupt knowledge needed for previous tasks, leading to catastrophic forgetting~\cite{mccloskey1989catastrophic, PNAS2017EWC, ijcai2025p715}.

\begin{figure}[t]
    \centering
    \includegraphics[width=0.96\columnwidth]{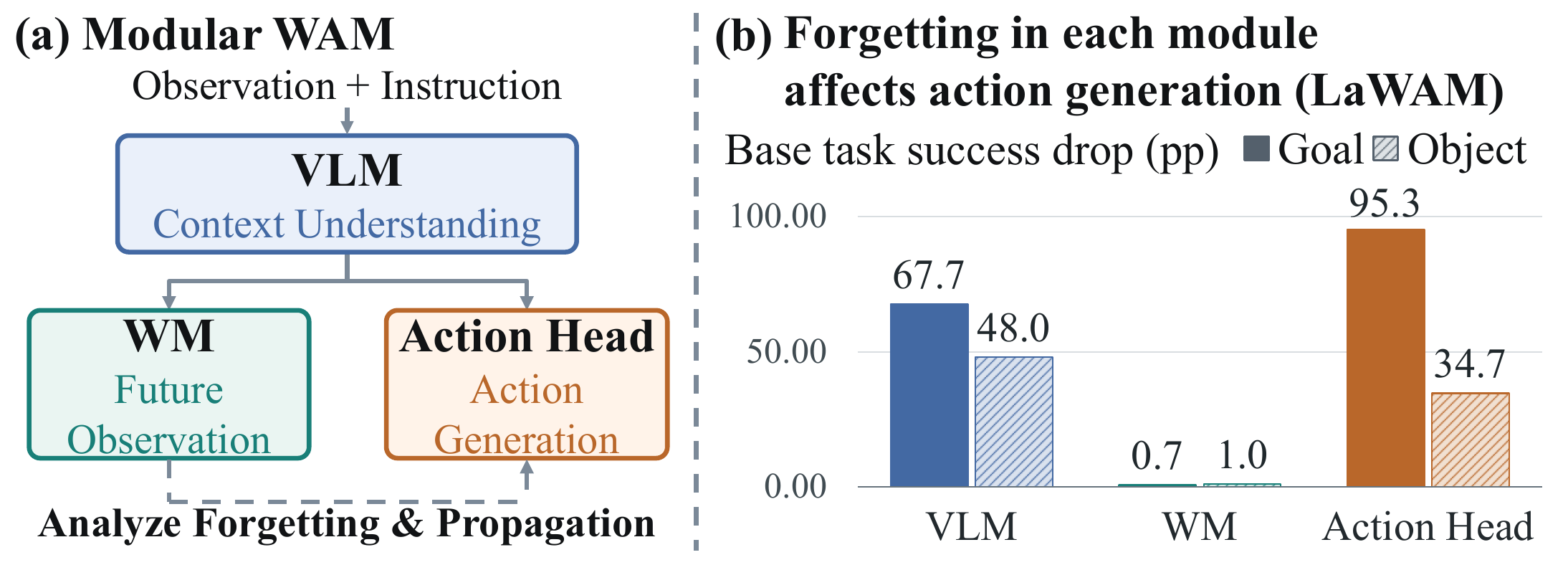}
    \vskip-0.1in
    \caption{
        (a) Modular architecture for analyzing forgetting and its propagation.
        (b) WAM modules differ in how much they forget and how strongly this affects final action generation.
    }
    \label{fig:intro}
    \vskip-0.15in
\end{figure}

One effective strategy for mitigating such forgetting is experience replay (ER), which requires storing and revisiting past demonstrations~\cite{liu2023libero, zhu2022bottom}. Recent work reduces reliance on stored real data through generative replay, using WAMs to synthesize previous trajectories~\cite{govind2026world, song2026rifar, fang2026data}. However, its effectiveness remains sensitive to observation-action consistency of generated trajectories, while generation and replay training incur additional computational costs~\cite{romer2026clare, jeong2026saram}. These limitations motivate replay-free CIL, which avoids rehearsing and removes the need to store or generate historical trajectories. Despite these benefits, replay-free CIL tailored to WAMs remains underexplored.

A promising replay-free approach combines parameter isolation with model expansion, allocating dedicated capacity to new tasks while keeping previously learned task parameters and shared components fixed~\cite{wang2025self, lei2025dynamic, romer2026clare, jeong2026saram, yu2026hidra}. This supports new task adaptation without overwriting existing knowledge, thereby mitigating forgetting. However, as task-specific parameter sets accumulate, a key challenge is determining which set to activate at inference time when task identifiers are unavailable. For WAMs, the design must therefore address both where to allocate new capacity and how to select the appropriate task-specific parameters.

These decisions must account for WAMs' modular structure and predictive capabilities. Many WAMs employ a vision-language model (VLM), a world model (WM), and an action head for context understanding, world prediction, and action generation, respectively (Fig.~\ref{fig:intro}(a)). Since updates to one module can alter the inputs to another, overall performance degradation alone provides limited guidance on which modules require task-specific adaptation and which can remain shared. Moreover, world predictions could provide supervisory signals for new task learning and complementary evidence for selecting task-specific parameters, yet their use for replay-free CIL remains underexplored. These gaps motivate two connected research questions: \textit{\textbf{(1) How does forgetting manifest within individual WAM modules, and how do its effects propagate across modules?} \textbf{(2) How can these findings guide modular adaptation, and how can world predictions support replay-free task learning and parameter selection?}}

To address these questions, we first conduct a modular analysis of forgetting across WAM architectures. We find that forgetting in VLM-based context understanding strongly affects downstream action generation, while the action head itself is highly susceptible to forgetting. Notably, WM updates have comparatively limited direct effects on action generation, despite degradation in future observation prediction (Fig.~\ref{fig:intro}(b)). Guided by these findings and the replay-free objective, we propose a modular design that allocates isolated task-specific capacity to context understanding and action generation while freezing and sharing the WM to preserve stable predictive knowledge. Our controlled experiments further support the feasibility of this design, showing that the frozen WM retains reusable predictive capabilities and enables effective new task learning.

Building on this analysis, we propose \textbf{W}orld-\textbf{I}nformed \textbf{S}kill \textbf{E}xpansion and \textbf{S}election (WISES), a replay-free CIL framework for modular WAMs. WISES expands task-specific parameters for context understanding and action generation, organizing each set of parameters into a skill while keeping previous skills fixed. The WM learned during base training remains frozen, while its prediction loss supervises the adaptation of upstream contexts for new tasks. To select among the skills at inference time, WISES introduces a two-stage World-Informed Skill Selector. WISES first retrieves candidate skills using context representations of the current instruction and observation. It then refines the selection by matching the shared WM's predicted future changes to the dynamics patterns learned for each candidate. Experiments on LaWAM~\cite{chen2026lawam} and VLA-JEPA~\cite{sun2026vla} demonstrate effective new task learning and retention of prior task performance. Our main contributions are as follows:

\begin{itemize}
    \item We present, to our knowledge, the first systematic study of module-wise forgetting and its cross-module propagation in modular WAMs, providing guidance on where to preserve knowledge and where to introduce capacity.

    \item We propose WISES, to our knowledge the first replay-free CIL framework tailored to modular WAMs. It combines skill expansion around a frozen shared world model with a two-stage world-informed skill selector that uses contextual relevance and predicted world dynamics.

    \item Experiments demonstrate that WISES effectively learns new tasks and retains prior task performance, supporting its applicability across multiple WAM architectures.
\end{itemize}

\section{Related Work}
\label{sec:related_work}

\begin{table}[t]
    \centering
    \setlength{\abovecaptionskip}{2pt}
    \setlength{\belowcaptionskip}{2pt}
    \caption{Comparison with representative CIL methods.}
    \label{tab:cil_positioning}
    \fontsize{9}{9.4}\selectfont
    \setlength{\tabcolsep}{0.95pt}
    \renewcommand{\arraystretch}{0.77}
    \setlength{\aboverulesep}{0.5pt}
    \setlength{\belowrulesep}{0.5pt}
    \newcommand{\cilhead}[1]{{\fontsize{8}{8.7}\selectfont
        \begin{tabular}{@{}>{\bfseries}c@{}}#1\end{tabular}}}
    \newcommand{\cilyes}{\textcolor[HTML]{187F78}{\ensuremath{\checkmark}}}
    \newcommand{\cilno}{\textcolor[HTML]{75818A}{\ensuremath{\times}}}
    \begin{tabularx}{\columnwidth}{lccc<{\hspace{5pt}}>{\centering\arraybackslash}Xc}
        \toprule
        \cilhead{Method} & \cilhead{Replay-\\free} & \cilhead{WAM\\CIL} &
        \cilhead{World\\guidance} &
        \makebox[\linewidth][c]{\cilhead{Forgetting analysis\\guides design}} &
        \cilhead{Cross\\architectures} \\[0.7pt]
        LOTUS~\cite{wan2024lotus}     & \cilno  & \cilno  & \cilno  & \cilno  & \cilno  \\
        CLARE~\cite{romer2026clare}   & \cilyes & \cilno  & \cilno  & \cilno  & \cilyes \\
        HIDRA~\cite{yu2026hidra}      & \cilyes & \cilno  & \cilno  & \cilno  & \cilno  \\
        REGEN~\cite{govind2026world}  & \cilno  & \cilyes & \cilno  & \cilno  & \cilno  \\
        RIFAR~\cite{song2026rifar}    & \cilno  & \cilyes & \cilyes & \cilno  & \cilno  \\
        R$^2$-WAM~\cite{fang2026data} & \cilno  & \cilyes & \cilyes & \cilno  & \cilno  \\
        \rowcolor[HTML]{EAF5F2}
        \textbf{WISES}                & \cilyes & \cilyes & \cilyes & \cilyes & \cilyes \\
        \bottomrule
    \end{tabularx}
    \vskip-0.15in
\end{table}

\textbf{World Action Models.} WAMs incorporate prediction of future observations or their representations into robot policy learning and action generation~\cite{cen2025worldvla, yuan2026fast, wang2026world, li2026causal, lu2026making, intelligence2026pi, ni2026gigaworld, lyu2026lda}. Some approaches adopt modular architectures with distinct components for context understanding, world prediction, and action generation. For example, LaWAM conditions actions on visual features predicted by a latent world model~\cite{chen2026lawam}, while VLA-JEPA uses latent world modeling to learn action-relevant representations for a separate action head~\cite{sun2026vla}. Other approaches, including UWM~\cite{zhu2025uwm} and Cosmos Policy~\cite{kim2026cosmos}, jointly model future observations and actions through shared parameters. Focusing on modular WAMs, we analyze forgetting to guide replay-free CIL.

\vskip0.04in
\noindent\textbf{Continual Imitation Learning.}
Recent CIL research explores how vision-language-action (VLA) models~\cite{pmlr-v270-kim25c, pmlr-v229-zitkovich23a, pmlr-v305-black25a, zheng2026x, shukor2025smolvla, zheng2025flare, xia2026vlaflow} learn tasks sequentially from demonstrations while retaining prior capabilities. Replay-based methods revisit historical demonstrations or features~\cite{gao2021cril, wan2024lotus, roy2025m2distill, wu2025continually, du2026memory, yu2026lifelong, lei2025dynamic}. To reduce reliance on historical data and the associated replay costs, replay-free methods preserve prior knowledge through expansion or constrained updates~\cite{liu2024tail, lee2024incremental, wang2026orthoskillvla}. CLARE combines adaptive adapter expansion with routing~\cite{romer2026clare}. SARAM sparsely allocates and reuses adapters, merging task-specific updates~\cite{jeong2026saram}. HIDRA separates instruction-level expert retrieval from context-dependent refinement~\cite{yu2026hidra}. In contrast, we study replay-free CIL for modular WAMs, exploiting their ability to predict future observations to guide new task learning and assess skill compatibility beyond contextual relevance.

\begin{figure*}[ht!]
    \centering
    \includegraphics[width=0.94\textwidth]{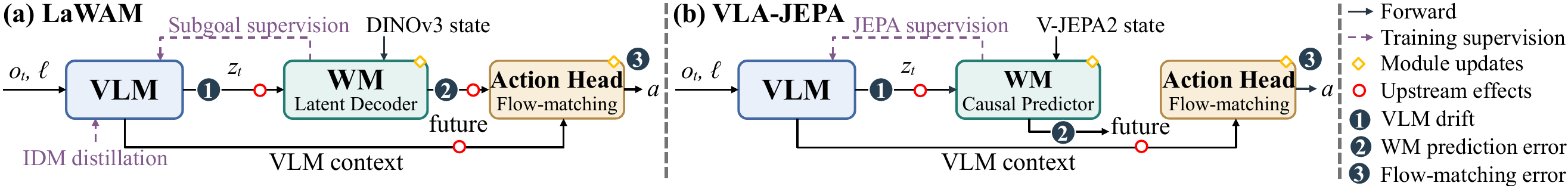}
    \vskip-0.1in
    \caption{
        Modular architectures and forgetting analysis locations for LaWAM and VLA-JEPA.
        Diamond and circle markers denote controlled substitutions of module parameters and upstream inputs between Base and incremental checkpoints to assess their effects.
    }
    \vskip-0.2in
    \label{fig:modular_analysis}
\end{figure*}

\vskip0.04in
\noindent\textbf{Continual Learning with WAMs.}
CIL with WAMs is an emerging direction. Existing methods exploit WAMs' future prediction capability to generate pseudo-trajectories for replay. REGEN recurrently synthesizes past task trajectories~\cite{govind2026world}. RIFAR combines reliability screening with drift-aware replay selection~\cite{song2026rifar}, while R$^2$-WAM improves generated trajectories through completion-aware truncation and physical-consistency filtering~\cite{fang2026data}. These approaches depend on generation quality and incur replay-training costs. In contrast, our replay-free WISES is guided by a systematic analysis of module-wise forgetting and cross-module propagation. It uses predicted future dynamics for skill selection rather than replay generation, offering an alternative use of WAM future prediction for CIL (Table~\ref{tab:cil_positioning}).
\section{Preliminary}

\subsection{Modular World Action Models}
\label{sec:modular_wams}

% Unlike conventional policies that map observations and instructions directly to actions, WAMs predict both robot actions and future observations~\cite{wang2026unified, li2026causal, ye2026world}. At time $t$, $o_t$ denotes the robot's observations, including multi-view RGB images and proprioceptive states, while $\ell$ denotes the natural language instruction. We summarize these predictive capabilities through the joint conditional distribution~\cite{fang2026data}:

WAMs combine action modeling with prediction of future observations or visual representations~\cite{wang2026unified, li2026causal, ye2026world}. Given observations $o_t$, including multi-view RGB images and proprioceptive states, and natural language instruction $\ell$ at time $t$, their predictive capabilities can be summarized as~\cite{fang2026data}:
\vskip-0.1in
\begin{equation}
    p_{\theta}\!\left(
        a_{t:t+H-1}, \hat{o}_{t+1:t+H}
        \mid o_t, \ell
    \right),
    \label{eq:wam_prediction}
\end{equation}
\vskip-0.02in
\noindent
where $a_{t:t+H-1}$ is an action chunk of horizon $H$, and $\hat{o}_{t+1:t+H}$ denotes future observations or their latent representations. A common architecture for WAMs adopts a modular design~\cite{chen2026lawam,sun2026vla}, comprising a VLM, a WM, and an action head. The VLM first extracts context representations $z_t$ from $o_t$ and $\ell$. These representations $z_t$ condition the WM, which combines them with visual features of $o_t$ to predict future states $\hat{o}_{t+1:t+H}$. During training, the world prediction loss backpropagates through the WM to supervise upstream VLM representations. Alongside world prediction, the action head uses $z_t$ as latent conditioning to generate $a_{t:t+H-1}$. Depending on the architecture, the action head may incorporate the WM's predicted future features.

% where $a_{t:t+H-1}$ is an action chunk of horizon $H$, and $\hat{o}_{t+1:t+H}$ denotes future visual observations or their latent representations. A common architecture for WAMs adopts a modular design~\cite{chen2026lawam,sun2026vla}, comprising a VLM, a WM, and an action head with parameters $\theta=(\theta_{\mathrm{VLM}},\theta_{\mathrm{WM}},\theta_{\mathrm{AH}})$.
% The VLM first extracts context representations $z_t$ from the observation $o_t$ and instruction $\ell$. These representations $z_t$ condition the WM, which combines them with visual features of $o_t$ to predict future states $\hat{o}_{t+1:t+H}$. During training, gradients from the world prediction loss propagate through the WM to the upstream VLM, encouraging its representations to capture task-relevant dynamics. Alongside world prediction, the action head uses VLM-derived representations as latent conditioning to generate executable action chunks $a_{t:t+H-1}$. Depending on the architecture, the action head may incorporate the WM's predicted future features.

LaWAM~\cite{chen2026lawam} and VLA-JEPA~\cite{sun2026vla} are representative modular WAMs that differ in module implementations, latent-action supervision, and action head inputs (Fig.~\ref{fig:modular_analysis}). LaWAM supervises latent actions through distillation from an inverse dynamics model (IDM) and conditions action generation on both VLM representations and WM outputs, whereas VLA-JEPA shapes latent action tokens through world-prediction supervision and conditions action generation only on the VLM representations. We study both to analyze forgetting and evaluate WISES across architectures.

\subsection{Continual Imitation Learning Setup}
\label{sec:cil}

We consider replay-free CIL over tasks $\{\mathcal{T}_m\}_{m=1}^{M}$, each associated with an instruction $\ell_m$ and demonstrations $\mathcal{D}_m=\{(\ell_m,\tau_i^m)\}_{i=1}^{N_m}$, where $\tau_i^m$ consists of observation--action pairs. At each incremental stage $m$, the model aims to learn the incoming task while retaining prior capabilities, without replaying stored or generated past task data. Following prior protocols~\cite{wan2024lotus,yu2026lifelong,govind2026world,song2026rifar}, we first jointly adapt a WAM to an initial set of $B$ tasks using $\mathcal{D}_{\mathrm{base}}=\bigcup_{m=1}^{B}\mathcal{D}_m$, a stage termed \emph{base training}. The remaining tasks $\mathcal{T}_{B+1},\ldots,\mathcal{T}_{M}$ are then introduced one at a time. This setting models a scenario in which WAMs first acquire an initial repertoire of capabilities and subsequently learn new tasks.

% We consider replay-free CIL over a sequence of tasks $\{\mathcal{T}_k\}_{k=1}^{K}$. Each task $\mathcal{T}_k$ is specified by an instruction $\ell_k$ and provides a demonstration dataset $\mathcal{D}_k=\{(\ell_k,\tau_i^k)\}_{i=1}^{N_k}$, where each trajectory $\tau_i^k$ consists of observation--action pairs. At each incremental stage, the model aims to learn the incoming task from its demonstrations while retaining prior capabilities, without replaying stored or generated past-task data. Evaluation covers all tasks encountered so far. Following prior protocols~\cite{wan2024lotus,yu2026lifelong,govind2026world,song2026rifar}, we first jointly adapt a pretrained WAM to an initial set of $B$ tasks using $\mathcal{D}_{\mathrm{base}}=\bigcup_{k=1}^{B}\mathcal{D}_k$, a stage termed \emph{base training}. The remaining tasks $\mathcal{T}_{B+1},\ldots,\mathcal{T}_{K}$ are then introduced one at a time. This setting models a deployment scenario in which robots first acquire an initial repertoire of capabilities and subsequently learn new tasks.
\section{Forgetting Analysis and Design Implications}

Using parameter expansion for replay-free CIL~\cite{romer2026clare} requires deciding which WAM components to share and where to add capacity. We analyze forgetting within individual modules and its propagation (Sec.~\ref{sec:modular_forgetting}). Guided by these findings, we formulate a modular design hypothesis for knowledge preservation and adaptation, and empirically assess its feasibility through experiments (Sec.~\ref{sec:design_implication}).

\begin{figure*}[t]
    \centering
    \includegraphics[width=\textwidth]{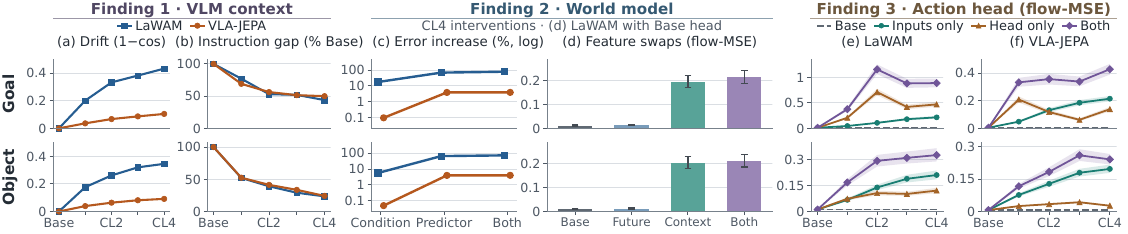}
    \vskip-0.15in
    \caption{
        Module-wise forgetting and its propagation during sequential fine-tuning on LIBERO Goal (top) and Object (bottom).
    }
    \vskip-0.2in
    \label{fig:forgetting_analysis}
\end{figure*}

\subsection{Module-wise Forgetting and Propagation}
\label{sec:modular_forgetting}

We analyze LaWAM and VLA-JEPA on the Goal and Object suites of LIBERO~\cite{liu2023libero}, a benchmark for lifelong robot learning. For each suite, we first train each model on six tasks specified by distinct instructions (\textit{Base}), then sequentially finetune the whole model on the remaining four tasks, introducing one task at each incremental stage (\textit{CL1--CL4})~\cite{wan2024lotus,yu2026lifelong,govind2026world,song2026rifar}. At every stage, we use the same base task demonstrations to measure changes from \textit{Base} in VLM context representations, WM predictions, and action head outputs. To distinguish the effects of upstream changes from module updates, we replace input representations or module parameters while holding the remaining factors fixed (Fig.~\ref{fig:modular_analysis}). See \underline{\textbf{Appendix.~\ref{app:forgetting_analysis}}} for more details.

% We also measure success rate (SR) on the base tasks after replacing selected Base modules with their CL4 counterparts.
\vskip0.02in
\noindent\textbf{Finding 1: VLM context drifts and becomes less instruction-separable.} The VLM constructs contexts from observations and instructions to support world prediction and action generation. We feed the same base task observation $o_{\mathrm{base}}$ and corresponding instruction $\ell^+$ to the \textit{Base} VLM and the VLM obtained after learning incremental task $m>B$. We measure drift $D_m$ by the mean cosine distance between corresponding context tokens. To further characterize this drift, we assess how instruction separation evolves. Holding $o_{\mathrm{base}}$ fixed, we compare the context under $\ell^+$ with that under each of the four incremental-task instructions $\ell^-$. Instruction-gap retention $R_m$ averages these distances after normalizing each by its value at \textit{Base}. Writing $z_s^\pm=z_s(o_{\mathrm{base}},\ell^\pm)$ for $s\in\{\mathrm{base},m\}$, we obtain:

\vskip-0.15in
\begin{equation}
\label{eq:vlm_forgetting}
D_m=\left\langle d(z_m^+,z_{\mathrm{base}}^+)\right\rangle,
\quad
R_m=\left\langle
\frac{d(z_m^+,z_m^-)}{d(z_{\mathrm{base}}^+,z_{\mathrm{base}}^-)}
\right\rangle,
\end{equation}
% \vskip-0.05in
\noindent
where $d(u,v)$ is the mean of $1-\cos(u,v)$, and $\langle\cdot\rangle$ denotes hierarchical averaging with equal weight per base task. Both architectures show increasing context drift and narrowing instruction gaps (Fig.~\ref{fig:forgetting_analysis}(a,b)). By \textit{CL4}, instruction-gap retention falls to 44--50\% on Goal and 24\% on Object. These results reveal signs of forgetting in VLM context.

\begin{table}[t]
    \centering
    \caption{Success rate (\%) after swapping \textit{CL4} modules into the base policy. Dashes mark redundant VLA-JEPA WM swaps.}
    \vskip-0.1in
    \label{tab:closed_loop_swaps}
    \fontsize{8.5}{10.2}\selectfont
    \setlength{\tabcolsep}{1.4pt}
    \begin{tabular*}{\linewidth}{@{\extracolsep{\fill}}ll*{6}{c}@{}}
        \toprule
        Model & Suite & Base & WM & VLM & VLM+WM & Head & Full CL4 \\
        \midrule
        LaWAM & Goal   & 95.33 & 94.67 & 27.67 & 21.00 &  0.00 &  0.00 \\
              & Object & 99.33 & 98.33 & 51.33 & 51.00 & 64.67 & 45.00 \\
        \midrule
        VLA-JEPA & Goal   & 97.67 & --- & 10.00 & --- & 37.67 & 0.00 \\
                 & Object & 98.67 & --- & 16.67 & --- & 66.67 & 36.67 \\
        \bottomrule
    \end{tabular*}
    \vskip-0.15in
\end{table}

\noindent\textbf{Finding 2: WM prediction degrades, with limited direct propagation to action generation.} The WM predicts future observations, and its prediction loss also supervises upstream representation learning. We examine how changes in its input conditions and predictor parameters contribute to forgetting during CIL. With observed states and future targets fixed, let $e_{ij}$ denote the mean relative-$L_2$ prediction error of predictor $W_i$ under the latent-action condition $c_j$ derived from VLM context $z_j(o,\ell)$, where $i,j\in\{\mathrm{base},m\}$. For both architectures, we change the condition while keeping the \textit{Base} predictor fixed, or change the predictor while keeping the \textit{Base} condition fixed. Relative to the common base error $e_{\mathrm{base}}=e_{\mathrm{base},\mathrm{base}}$, the two increases are:
\begin{equation}
\label{eq:wm_forgetting}
\Delta_{\mathrm{cond}}^{(m)}
=\frac{e_{\mathrm{base},m}-e_{\mathrm{base}}}{e_{\mathrm{base}}},
\quad
\Delta_{\mathrm{pred}}^{(m)}
=\frac{e_{m,\mathrm{base}}-e_{\mathrm{base}}}{e_{\mathrm{base}}}.
\end{equation}

Changing either the upstream condition or the predictor increases WM prediction error on both suites, with a larger increase from changing the predictor alone. Changing both yields the largest increase in each case (Fig.~\ref{fig:forgetting_analysis}(c)). The much milder degradation in VLA-JEPA than in LaWAM may reflect differences in their WM designs.

We next assess how prediction changes affect action generation. For LaWAM, keeping the \textit{Base} action head fixed, we compare four input configurations: all-\textit{Base} inputs, replacing only predicted future features, replacing only VLM context, and replacing both with their \textit{CL4} counterparts. Replacing future features alone produces a small increase in action flow-MSE, whereas replacing VLM context substantially increases the error (Fig.~\ref{fig:forgetting_analysis}(d)). Therefore, future feature substitutions produce substantially smaller action flow-MSE increases than VLM context substitutions. VLA-JEPA has no direct WM output connection to its action head. These results indicate limited direct propagation of WM prediction degradation to action generation.
% , although world-prediction supervision can influence action generation through VLM representations

\begin{table}[t]
    \centering
    \caption{Validation of the frozen \textit{Base} WM.}
    \vskip-0.1in
    \label{tab:wm_validation}
    \small
    \setlength{\tabcolsep}{2.8pt}
    \renewcommand{\arraystretch}{0.90}
    \begin{tabular*}{\linewidth}{@{\extracolsep{\fill}}ll*{4}{c}@{}}
        \toprule
        Model & Suite
        & \multicolumn{2}{c}{New task SR (\%) $\uparrow$}
        & \multicolumn{2}{c}{Native error $\downarrow$} \\
        \cmidrule(lr){3-4}\cmidrule(l){5-6}
        & & w/ loss & w/o loss & Pretrained & Base \\
        \midrule
        LaWAM & Goal
        & \textbf{97.5} & 94.0 & 0.0916 & \textbf{0.0781} \\
        & Object
        & \textbf{100.0} & 99.0 & 0.0852 & \textbf{0.0648} \\
        \addlinespace[1pt]
        VLA-JEPA & Goal
        & \textbf{98.5} & 97.0 & 1.3714 & \textbf{1.1773} \\
        & Object
        & \textbf{99.5} & 98.0 & 1.3925 & \textbf{1.1812} \\
        \bottomrule
    \end{tabular*}
    \vskip-0.18in
\end{table}

\noindent\textbf{Finding 3: Action degradation stems from both upstream changes and head updates.}
The action head generates robot actions from upstream conditions, and its performance can degrade through changes in either these inputs or its parameters. Let $A_i$ denote the action head at checkpoint $i$ and $u_j$ its complete input conditions from checkpoint $j$. Using fixed base task observations and matched flow noise and time samples, we measure the mean action flow-MSE:
\begin{equation}
\label{eq:action_forgetting}
E_{ij}
=\left\langle \mathcal{L}_{\mathrm{flow}}(A_i;u_j)\right\rangle,
\quad i,j\in\{\mathrm{base},m\}.
\end{equation}

Changing the inputs alone ($E_{\mathrm{base},m}$) or the head alone ($E_{m,\mathrm{base}}$) raises flow-MSE above the \textit{Base} reference. Changing both ($E_{m,m}$) yields the largest offline error (Fig.~\ref{fig:forgetting_analysis}(e,f)), highlighting the contributions of both upstream changes and action head updates to forgetting.

\noindent\textbf{Closed-loop validation of module-wise forgetting.}
To link the offline diagnostics of context drift and prediction errors to control failures, we measure base task success rate (SR) after swapping \textit{CL4} modules into the \textit{Base} policy (Table~\ref{tab:closed_loop_swaps}). Swapping either the VLM or the action head alone lowers SR by at least 32\%. With the base VLM and action head fixed, swapping only the WM changes LaWAM’s SR by at most 1\% across the two suites.\textit{\textbf{ This suggests that WM drift has little direct effect on action generation, while the WM may contribute more during training through prediction loss gradients that shape VLM representations.}}

\begin{figure*}[t]
    \centering
    \includegraphics[width=0.91\textwidth]{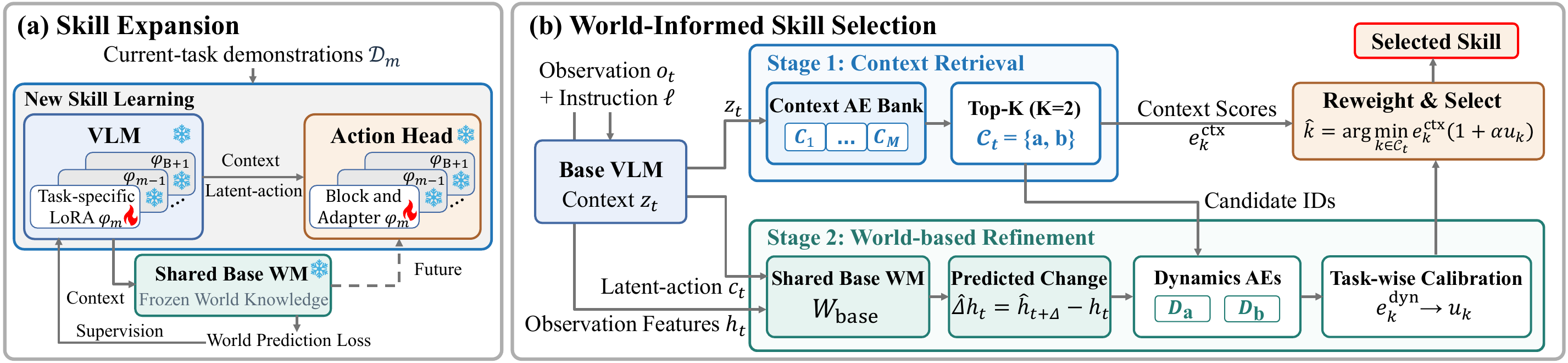}
    \vskip-0.1in
    \caption{Overview of WISES. (a) Task-specific skills are learned by expanding the VLM and action head while sharing a frozen WM. (b) A two-stage selector retrieves context-based candidates and refines their scores through calibrated matching of WM-predicted dynamics.}
    \vskip-0.15in
    \label{fig:wiser_pipeline}
\end{figure*}

\subsection{Design Implications and Validation}
\label{sec:design_implication}

Guided by these findings, we pursue replay-free CIL through parameter isolation and expansion. The substantial effects of VLM context drift and action head updates motivate allocating task-specific capacity to both modules. Meanwhile, the direct effects of WM drift are comparatively limited, motivating us to freeze and share the WM obtained after base training. Freezing protects its predictive knowledge from being overwritten, while sharing provides a reference for developing a common skill selector. We next test \textbf{(I)} whether adapting the VLM and action head is sufficient to learn new tasks, and \textbf{(II)} whether the frozen WM retains predictive knowledge that can guide continual adaptation.

\textbf{(I)} At each incremental stage, we adapt the VLM and action head to the incoming task while keeping the \textit{Base} WM frozen. Gradients from the loss on predicted future features pass through the frozen WM to update the upstream VLM. With this supervision, mean new task SR over the four incremental stages ranges from 97.5\% to 100.0\%, showing that the policy can learn new tasks with the WM fixed. Disabling the WM prediction loss during adaptation lowers mean SR by 1.0--3.5\% (Table~\ref{tab:wm_validation}), indicating that the frozen WM provides useful supervision for new task learning.

\textbf{(II)} We further examine whether knowledge acquired during base training remains useful for subsequent tasks. We compare the frozen base WM with the original WM pretrained on large-scale video data before base task adaptation. At each incremental stage, both predictors receive the same adapted VLM conditions and observed states and are evaluated against identical future targets, so only the WM predictor parameters differ. Under each architecture's native prediction protocol, the base WM achieves lower future errors on all incremental tasks. Averaged across these tasks, the relative error reductions are 14.7\%/23.9\% for LaWAM and 14.2\%/15.2\% for VLA-JEPA on Goal/Object (Table~\ref{tab:wm_validation}). These results support the reuse of base world knowledge under adapted contexts. See \underline{\textbf{Appendix.~\ref{app:wm_validation}}} for more details.
\section{Methodology}
\label{sec:wiser}
Building on the forgetting analysis, we propose WISES for replay-free CIL (Fig.~\ref{fig:wiser_pipeline}). It addresses two coupled questions: where to add capacity, and how to retrieve the skill. We expand the VLM and action head while sharing a frozen WM (Sec.~\ref{sec:wiser_expansion}), then combine anchored contexts and world predictions in a two-stage selector (Sec.~\ref{sec:wiser_selection}).

\subsection{Skill Expansion with a Shared World Model}
\label{sec:wiser_expansion}
Let $\theta^{\mathrm{base}}$ denote the base model after training on $B$ base tasks. We keep $\theta^{\mathrm{base}}$ fixed, and introduce a skill for each new task $m$ as a pair of task-specific parameter sets:
\vskip-0.06in
\begin{equation}
    \phi_m=(\phi_m^{\mathrm{VLM}},\phi_m^{\mathrm{AH}}), \qquad m>B.
    \label{eq:wiser_skill}
\end{equation}
\vskip-0.05in

In practice, we add LoRAs~\cite{hu2022lora} to the VLM and train private copies of selected action head blocks together with lightweight adapters. This allocates plasticity to both modules implicated by our forgetting analysis while retaining the shared world knowledge. Each new skill starts from the same base model and is optimized using only $\mathcal{D}_m$:

\vskip-0.06in
\begin{equation}
    \phi_m^{*}=\arg\min_{\phi_m}
    \mathcal{L}_{\mathrm{native}}
    (\theta^{\mathrm{base}},\phi_m;\mathcal{D}_m).
    \label{eq:wiser_train}
\end{equation}
\vskip-0.05in

We retain the backbone's native action and auxiliary losses in $\mathcal{L}_{\mathrm{native}}$, including future prediction. During skill training, the adapted VLM conditions the frozen WM, whose prediction loss gradients update the new VLM parameters. After learning, $\phi_m^{*}$ is frozen, and subsequent tasks add new skills without changing earlier policy branches, mitigating forgetting. However, retaining prior behavior at inference still requires selecting the appropriate skill.

\subsection{World-Informed Skill Selection}
\label{sec:wiser_selection}
To use the accumulated skills at inference, we need a selector that identifies the skill appropriate for the current observation and instruction. The VLM context representation provides a basis for this selection: it jointly encodes both inputs and underlies the latent action condition~\cite{chen2026lawam,sun2026vla}. However, similarity in context space does not assess whether the predicted state changes match a task's learned dynamics patterns. We therefore use the shared WM to provide an additional matching criterion. This leads to a two-stage selector: context reconstruction first retrieves plausible task candidates, and compatibility with WM-predicted changes then refines their scores through task-wise calibration.

\noindent
\textbf{Stage 1: Context retrieval.}
Given $(o_t,\ell)$, we extract the context representation $z_t$
from the hidden states at the latent action query-token positions
of the frozen base VLM. Using this branch for all tasks allows
us to compare contexts in a common feature space shaped by
pretraining and base task adaptation. This reference stays fixed and stable as new skills are learned. For each task $i$, we train an independent context autoencoder (AE) $C_i$ on $\mathcal{D}_i$ to reconstruct the normalized context $\bar z_t=\mathcal{N}(z_t)$, where $\mathcal{N}$ denotes token-wise layer normalization. By learning to reconstruct these representations, each AE characterizes its task’s context distribution. Let $\mathcal{I}_m$ index the task entries eligible for selection at stage $m$. At inference, each eligible AE reconstructs the same $\bar z_t$, and a lower reconstruction error indicates a closer match to the context patterns learned from that task's demonstrations. We retrieve the top-$K$ candidates as:
\vskip-0.15in
\begin{equation}
    e_k^{\mathrm{ctx}}
    = \operatorname{MSE}\bigl(C_k(\bar z_t),\bar z_t\bigr),\;
    \mathcal{C}_t
    = \operatorname{Top}_{K}\!
       \left(\{-e_k^{\mathrm{ctx}}\}_{k\in\mathcal{I}_m}\right).
\label{eq:wiser_context}
\end{equation}

Ranking the negative errors selects the indices of the
$\min(K,|\mathcal{I}_m|)$ lowest reconstruction errors.
If only one candidate is retained, we select it directly.
Otherwise, we pass the candidates to stage 2 for
refinement using the WM.

\noindent
\textbf{Stage 2: World-based refinement.}
To refine the context-based candidates, we assess whether the state changes predicted by the frozen base WM match the dynamics patterns associated with each candidate task. Let $h_t$ denote current observation features and $c_t$ the base latent-action condition derived from the base VLM context $z_t$. The frozen WM $W^{\mathrm{base}}$ produces one shared forecast over horizon $\Delta$:
\vskip-0.15in
\begin{equation}
    \hat h_{t+\Delta}=W^{\mathrm{base}}(h_t,c_t),\qquad
    \Delta\hat h_t=\hat h_{t+\Delta}-h_t.
    \label{eq:wiser_world}
\end{equation}
\vskip-0.03in
% For each task $k$, we train a dynamics AE $D_k$ on the changes
% predicted by the same base branch from its demonstrations
% $\mathcal{D}_k$. $D_k$ learns to reconstruct these changes $\Delta\hat h_t$, thereby characterizing the task's typical predicted dynamics. For each candidate $k\in\mathcal{C}_t$, we measure the mismatch as:

For each task $i$, we apply the same frozen base branch to $\mathcal{D}_i$, and train a dynamics AE $D_i$ to
reconstruct the predicted change $\bar\delta_t=\mathcal{N}(\Delta\hat h_t)$ using the current features $\bar h_t=\mathcal{N}(h_t)$ and $\bar\delta_t$ as input. At inference, each candidate $k\in\mathcal{C}_t$ evaluates the same pair $(\bar h_t,\bar\delta_t)$ through its $D_k$:
\vskip-0.05in
\begin{equation}
    e_k^{\mathrm{dyn}}
    =\operatorname{MSE}\bigl(
    D_k(\bar h_t,\bar\delta_t),\bar\delta_t\bigr).
    \label{eq:wiser_dynamics}
\end{equation}
% \vskip-0.05in

The frozen WM anchors these task-specific patterns in a stable prediction space. Each candidate AE evaluates the same predicted change against its own learned patterns, providing a dynamics-based matching signal. To use these dynamics signals to refine the context scores, we account for the different reconstruction error scales of individual AEs. After fitting $D_i$, we construct the empirical cumulative distribution function (CDF) $F_i$ of its reconstruction errors on task $i$'s training features. For candidate $k$, $q_k=F_k(e_k^{\mathrm{dyn}})$ gives the fraction of its reference errors at or below the current error. We retain context as the primary matching cue and penalize a candidate when its dynamics error falls in the upper tail of its own reference distribution:
\vskip-0.15in
\begin{equation}
    u_k=\frac{\max(0,q_k-q_0)}{1-q_0},\;
    \hat k=\arg\min_{k\in\mathcal{C}_t}
    e_k^{\mathrm{ctx}}(1+\alpha u_k),
    \label{eq:wiser_select}
\end{equation}
% \vskip-0.05in
\noindent
where $0\leq q_0<1$ sets the percentile threshold for penalizing a context score, and $\alpha\geq0$ controls the
penalty strength.

For each incremental task, we train its skill and then fit
its context and dynamics AEs without replay. At inference, WISES selects a best skill using world-informed skill selector, then activates the selected skill's parameters to generate the action chunk, or uses the base policy directly if a base task is selected. See \underline{\textbf{Appendix.~\ref{app:algorithm}}} for the pseudocode.

\section{Experiment}
\label{sec:experiment}

\subsection{Experimental Setup}
\label{sec:experimental_setup}

% Preamble:
% \usepackage{booktabs}
% \usepackage{amssymb}

% Preamble:
% \usepackage{booktabs}
% \usepackage{amssymb}
% \usepackage{graphicx}
% \usepackage{multirow}

% Required packages: booktabs, amssymb, graphicx

\begin{table*}[t]
\centering
\caption{
CIL results on LIBERO under CL-only and Grouped-Base. RF denotes replay-free. $\dagger$ and $\ddagger$ denote WISES with VLA-JEPA and LaWAM, respectively. SeqFT, ER, EWC, and SeqLoRA also use LaWAM. WISES results are averaged over three random seeds.
}
\vskip-0.1in
\label{tab:main_results}
\setlength{\tabcolsep}{2pt}
\renewcommand{\arraystretch}{1.08}
\resizebox{\textwidth}{!}{%
\begin{tabular}{@{}lc*{18}{r}@{}}
\toprule
Method & RF
& \multicolumn{9}{c}{CL-only}
& \multicolumn{9}{c}{Grouped-Base} \\
\cmidrule(lr){3-11}\cmidrule(lr){12-20}
& &
\multicolumn{3}{c}{LIBERO-Goal} &
\multicolumn{3}{c}{LIBERO-Object} &
\multicolumn{3}{c}{LIBERO-Spatial} &
\multicolumn{3}{c}{LIBERO-Goal} &
\multicolumn{3}{c}{LIBERO-Object} &
\multicolumn{3}{c}{LIBERO-Spatial} \\
\cmidrule(lr){3-5}\cmidrule(lr){6-8}\cmidrule(lr){9-11}
\cmidrule(lr){12-14}\cmidrule(lr){15-17}\cmidrule(lr){18-20}
& &
FWT$\uparrow$ & NBT$\downarrow$ & AUC$\uparrow$ &
FWT$\uparrow$ & NBT$\downarrow$ & AUC$\uparrow$ &
FWT$\uparrow$ & NBT$\downarrow$ & AUC$\uparrow$ &
FWT$\uparrow$ & NBT$\downarrow$ & AUC$\uparrow$ &
FWT$\uparrow$ & NBT$\downarrow$ & AUC$\uparrow$ &
FWT$\uparrow$ & NBT$\downarrow$ & AUC$\uparrow$ \\
\midrule
LOTUS & $\times$
& 72.50 & 23.33 & 60.46
& 72.00 & 15.33 & 64.38
& 65.50 & 37.00 & 47.83
& 82.40 & 21.17 & 67.94
& 72.40 & 15.11 & 62.15
& 67.80 & 23.44 & 52.73 \\

CLARE & $\checkmark$
& 71.00 & 2.89 & 69.54
& 75.00 & 27.22 & 62.08
& 70.50 & 7.56 & 66.88
& 69.60 & 1.13 & 68.90
& 59.60 & 5.74 & 56.60
& 68.20 & 15.19 & 57.63 \\

MLR-IFA & $\times$
& 79.00 & 9.67 & 74.21
& 85.00 & 10.67 & 80.58
& 87.50 & 16.56 & 79.92
& 83.60 & 15.44 & 72.88
& 90.40 & 5.17 & 87.47
& 89.40 & 13.35 & 80.73 \\

REGEN & $\times$
& 85.00 & 35.78 & 67.25
& 95.50 & 20.89 & 85.42
& 86.00 & 16.89 & 77.29
& 90.80 & 56.37 & 51.70
& 91.00 & 27.07 & 72.49
& 87.20 & 13.57 & 78.00 \\
\midrule
SeqFT & $\checkmark$
& \textbf{95.50} & 95.33 & 50.08
& 98.50 & 71.00 & 66.08
& \textbf{97.50} & 96.67 & 51.42
& \textbf{96.80} & 96.67 & 31.91
& \textbf{98.60} & 69.94 & 52.31
& \textbf{98.20} & 96.39 & 33.57 \\

EWC & $\checkmark$
& 94.50 & 94.00 & 48.83
& 98.50 & 65.56 & 68.58
& 96.50 & 94.00 & 51.46
& 93.80 & 93.56 & 30.73
& 97.60 & 64.63 & 54.83
& 97.80 & 87.83 & 39.10 \\

SeqLoRA & $\checkmark$
& 94.00 & 92.33 & 49.58
& 96.00 & 70.44 & 63.75
& 95.50 & 68.22 & 59.96
& 94.00 & 90.83 & 32.99
& 96.60 & 63.59 & 54.82
& 98.00 & 73.46 & 47.26 \\

ER & $\times$
& 92.50 & 9.56 & 87.00
& 97.00 & \textbf{3.44} & 95.25
& 97.00 & 14.00 & 89.75
& 94.20 & 10.46 & 86.76
& 97.20 & 8.76 & 91.02
& 98.00 & 9.39 & 91.70 \\

\midrule
WISES$^{\dagger}$ & $\checkmark$
& 92.67 & \textbf{0.37} & 92.47
& 96.83 & 4.48 & 94.96
& 91.50 & 10.41 & 87.47
& 87.87 & 1.30 & 86.90
& 91.53 & 5.65 & 88.80
& 91.80 & 3.54 & 89.50 \\

WISES$^{\ddagger}$ & $\checkmark$
& 93.67 & 1.56 & \textbf{92.83}
& \textbf{99.17} & 8.67 & \textbf{95.35}
& 92.50 & \textbf{1.33} & \textbf{91.74}
& 92.87 & \textbf{0.72} & \textbf{92.10}
& 92.60 & \textbf{2.00} & \textbf{91.28}
& 94.87 & \textbf{0.87} & \textbf{94.31} \\
\bottomrule
\end{tabular}%
}
\vskip-0.2in
\end{table*}

\begin{table}[t]
\centering
\caption{Instruction-paraphrase robustness.
Skill selection accuracy (\%) on LaWAM using original and
paraphrased instructions. Context AE + World denotes WISES.}
\vskip-0.12in
\label{tab:instruction_paraphrase}
\small
\setlength{\tabcolsep}{1pt}
\renewcommand{\arraystretch}{0.85}
\begin{tabular*}{\columnwidth}{@{\extracolsep{\fill}}lrrrr@{}}
\toprule
& \multicolumn{2}{c}{Goal}
& \multicolumn{2}{c}{Object} \\
\cmidrule(lr){2-3}\cmidrule(lr){4-5}
Method & Original & Paraphrased & Original & Paraphrased \\
\midrule
\multicolumn{5}{c}{\textit{CL-only}} \\
VLM text matching
& 100.00 & 91.25 & 100.00 & 71.25 \\
Context AE
& 95.83 & 93.50 & 73.75 & 72.29 \\
Context AE + World
& 97.50 & \textbf{96.83} & 81.25 & \textbf{76.48} \\
\midrule
\multicolumn{5}{c}{\textit{Grouped-Base}} \\
VLM text matching
& 100.00 & 88.00 & 100.00 & 73.52 \\
Context AE
& 94.50 & 89.18 & 85.93 & 79.27 \\
Context AE + World
& 95.17 & \textbf{92.08} & 89.26 & \textbf{82.94} \\
\bottomrule
\end{tabular*}
\vskip-0.12in
\end{table}

\noindent\textbf{Datasets and Protocol.}
We evaluate on LIBERO~\cite{liu2023libero} using three suites: Goal, Object, and Spatial, each comprising ten manipulation tasks. Following the same protocol in REGEN~\cite{govind2026world}, six tasks are learned during base training, followed by four tasks introduced sequentially. Each arriving task provides its full available demonstration set, and access to historical data follows each method's replay setting.

\vskip0.04in
\noindent\textbf{Baselines.}
We implement WISES on LaWAM~\cite{chen2026lawam} and VLA-JEPA~\cite{sun2026vla}. On LaWAM, we compare against sequential fine-tuning (SeqFT)~\cite{liu2023libero}, experience replay (ER)~\cite{liu2023libero}, elastic weight consolidation (EWC)~\cite{PNAS2017EWC}, and sequential LoRA (SeqLoRA)~\cite{hu2022lora} to assess the benefits of WISES under the same architecture. We further compare with VLA-based CIL methods, including CLARE~\cite{romer2026clare}, LOTUS~\cite{wan2024lotus}, and MLR-IFA~\cite{yu2026lifelong}, as well as REGEN~\cite{govind2026world}, a WAM-based CIL method. We additionally compare with the recent RIFAR~\cite{song2026rifar} under its evaluation protocol (\underline{\textbf{Appendix.~\ref{app:rifar}}}).

\vskip0.04in
\noindent\textbf{Evaluation and Metrics.}
Since existing methods adopt different metric settings, we reproduce baselines under a unified evaluation protocol~\cite{wan2024lotus, yu2026lifelong, govind2026world}. We report results under both \textit{CL-only}, which focuses on learning and retaining incremental tasks, and \textit{Grouped-Base}, which additionally tracks performance changes on base tasks. Each method is evaluated using 50 rollouts per evaluation. We report forward transfer (FWT), negative backward transfer (NBT), and area under the SR curve (AUC). FWT measures success on new tasks, reflecting the ability to acquire new skills. NBT measures performance drops on previous tasks, with lower values indicating less forgetting. AUC summarizes SRs across the learning process, reflecting overall CIL performance. See \underline{\textbf{Appendix}.~\ref{app:protocol}} for more details.

\vskip0.04in
\noindent\textbf{Implementation Details.}
For both LaWAM and VLA-JEPA, we start base training directly from
the original pretrained checkpoint without prior LIBERO-specific
fine-tuning. Following REGEN~\cite{govind2026world}, we use 10K
iterations for base training and 2K per incremental task. We train
all AEs for 1K iterations each. Across all suites and stages, we fix the context shortlist size at $K=2$ and use $q_0=0.90$ and $\alpha=0.20$. The \underline{\textbf{Appendix.~\ref{app:implementation}}} provides further details.

% For baselines, we use published configurations~\cite{romer2026clare,wan2024lotus,yu2026lifelong}
% or released checkpoints~\cite{govind2026world}. ER, LOTUS, and
% MLR-IFA store five trajectories per past task, while REGEN uses
% ten generated trajectories for replay. WISES uses no replay.
% The Appendix provides further implementation details.
\begin{figure}[t]
    \centering
    \includegraphics[width=\columnwidth]{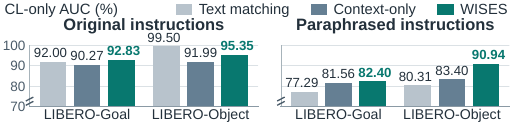}
    \vskip-0.1in
    \caption{AUC for original and paraphrased instructions.}
    \label{fig:instruction_auc}
    \vskip-0.2in
\end{figure}

\begin{figure*}[t]
    \centering
    \includegraphics[width=\textwidth]{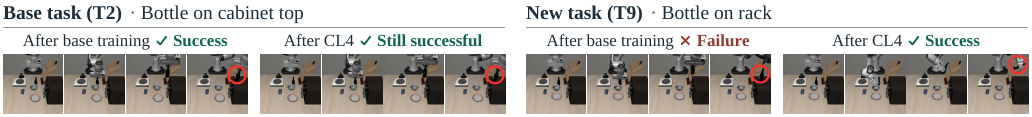}
    \vskip-0.15in
    \caption{WISES learns to complete new tasks it initially failed while continuing to succeed on earlier tasks. (Zoom in for details.)}
    \label{fig:visualization}
    \vskip-0.1in
\end{figure*}

\begin{figure*}[t]
    \centering
    \includegraphics[width=0.9\textwidth]{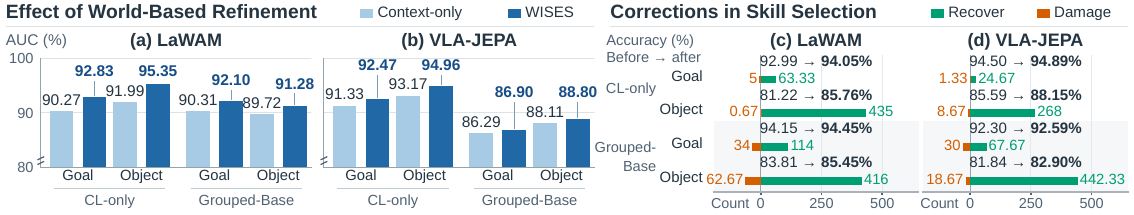}
    \vskip-0.12in
    \caption{Effect of world-based refinement.
    (a,b) AUC of context-only selection and WISES.
    (c,d) Cumulative Recover/Damage counts, with selection accuracy before and after refinement shown above the bars. Results are averaged over three random seeds.}
    \label{fig:world_refinement}
    \vskip-0.2in
\end{figure*}

\subsection{Comparison Results}
\label{sec:main_results}

Table~\ref{tab:main_results} compares WISES with state-of-the-art CIL methods, including VLA- and WAM-based approaches. WISES achieves the best AUC across all three suites and both evaluation settings. In particular, compared with the WAM-based REGEN, WISES with LaWAM improves AUC by an average of 16.65 and 25.16 percentage points across the three suites under CL-only and Grouped-Base. Under the same LaWAM backbone, conventional replay-free strategies suffer from substantial forgetting. ER performs strongly, yet WISES achieves higher AUC. Meanwhile, its FWT remains competitive with other LaWAM-based methods and consistently exceeds that of the dedicated CIL baselines. Notably, higher FWT in several baselines is accompanied by severe forgetting, suggesting that these methods prioritize new task learning without sufficiently protecting previous knowledge. WISES also performs strongly with VLA-JEPA, outperforming REGEN in AUC across both settings. Its effectiveness on both LaWAM and VLA-JEPA supports the applicability of WISES across architectures.

\subsection{Algorithm Analysis}
Using two tasks from LIBERO-Goal as an example, we illustrate how WISES incrementally learns previously unseen tasks while keeping earlier skills fixed to mitigate forgetting (Fig.~\ref{fig:visualization}). We next analyze WISES, focusing on the rationale for its two-stage world-informed approach to skill selection.

\noindent\textbf{Robustness to instruction paraphrases.}
WISES selects skills in two stages using context and world dynamics. A natural alternative is to select skills directly by matching VLM instruction embeddings against a bank of task instructions. In deployment, however, a user may request the same behavior in different words. We therefore test whether direct matching remains reliable under meaning-preserving paraphrases. Table~\ref{tab:instruction_paraphrase} shows that text matching
achieves 100\% skill selection accuracy with canonical instructions, but degrades when their wording changes. Context AE provides more stable selection under these rewrites. World-based refinement improves paraphrase accuracy by 2.90--4.19\%, indicating that predicted dynamics provide useful information beyond context similarity. In closed-loop evaluation with paraphrases, WISES outperforms text matching in LaWAM's CL-only AUC by 5.11\% and 10.63\% (Fig.~\ref{fig:instruction_auc}). These results support combining contextual relevance with world dynamics for more reliable skill selection.

\noindent\textbf{Effect of world refinement.}
We further examine whether world refinement improves closed-loop performance and how it changes skill selection. Fig.~\ref{fig:world_refinement} evaluates our world-informed skill selector by comparing context-only selection with full WISES. On LaWAM, context AE alone achieves AUCs of 89.72--91.99\%. World-based refinement uses predicted world dynamics to re-rank the context candidates, improving AUC by 1.56--3.36\% across evaluation settings. To understand how refinement contributes to these gains, we compare selections before and after refinement on the same observations. We count \textit{Recover} events, where an incorrect selection becomes correct, and \textit{Damage} events, where a correct selection becomes incorrect. Recoveries consistently outnumber damaging changes in all comparisons. These results show that predicted dynamics provide useful evidence for correcting errors left by context-based selection, improving both selection accuracy and closed-loop performance. VLA-JEPA exhibits the same trend in AUC and selection accuracy, further supporting the effectiveness.

\begin{table}[t]
\centering
\caption{Design ablations on LaWAM under CL-only. From top to
bottom, the three groups vary the dynamics AE reconstruction
target, the skill selector, and task-specific WM adaptation.}
\vskip-0.1in
\label{tab:representation_ablation}
\small
\setlength{\tabcolsep}{3pt}
\renewcommand{\arraystretch}{0.9}
\begin{tabular}{@{}lrrrrrr@{}}
\toprule
& \multicolumn{3}{c}{Goal}
& \multicolumn{3}{c}{Object} \\
\cmidrule(lr){2-4}\cmidrule(lr){5-7}
Variant
& FWT$\uparrow$ & NBT$\downarrow$ & AUC$\uparrow$
& FWT$\uparrow$ & NBT$\downarrow$ & AUC$\uparrow$ \\
\midrule
State $h_t$
& 91.50 & 1.56 & 90.13
& 99.50 & 12.22 & 93.58 \\

Future $\hat h_{t+\Delta}$
& 92.50 & 7.33 & 88.63
& 99.50 & 9.44 & 94.21 \\
\midrule
Dynamics only
& 21.50 & 11.33 & 14.75
& 99.50 & 8.81 & 95.01 \\

Skill context
& 78.00 & 2.67 & 75.79
& 92.50 & 10.11 & 88.17 \\
\midrule
WM LoRA
& 93.00 & 1.78 & 92.00
& 98.50 & 8.67 & 94.63 \\
\midrule
\textbf{WISES}
& 93.67 & 1.56 & \textbf{92.83}
& 99.17 & 8.67 & \textbf{95.35} \\
\bottomrule
\end{tabular}
\vskip-0.15in
\end{table}

\subsection{Ablation and Cost Analysis}
\label{sec:wises_analysis}

\noindent\textbf{Design ablations.}
To further analyze the design effectiveness of WISES, we vary what the dynamics AE reconstructs, how the selector uses context and predicted dynamics, and whether each skill adapts the WM (Table~\ref{tab:representation_ablation}). We first vary what the dynamics AE reconstructs while keeping context retrieval and the refinement rule fixed. The \textit{State} and \textit{Future} variants reconstruct their respective inputs, $h_t$ and $\hat h_{t+\Delta}$. WISES reconstructs the predicted change $\Delta\hat h_t$ conditioned on $h_t$ and yields the highest AUC.

For different selector design, we examine two alternatives. \textit{Dynamics only} selects skills directly by their dynamics scores. It nearly matches WISES on Object but achieves only 14.75 on Goal, indicating that dynamic information alone has substantial selection potential, although its effectiveness depends on the task suite. \textit{Skill context} retains both stages but uses each skill's adapted VLM to extract features for its context AE. Relative to the shared base VLM, this lowers AUC by 17.04 points on Goal and 7.18 on Object. This supports using the base VLM as a common reference during inference, allowing context compatibility to be assessed across skills within a shared feature space.

Finally, we revisit our choice to freeze the WM, motivated by our earlier finding. Compared with a variant that adds a WM LoRA adapter to each new skill, WISES achieves slightly higher AUC on both Goal and Object, further supporting this design. For incremental tasks with larger shifts in dynamics, a skill can still include a WM adapter without changing the two-stage selector, which selects skills using the frozen base VLM and WM.

\begin{figure}[t]
    \centering
    \includegraphics[width=0.85\columnwidth]{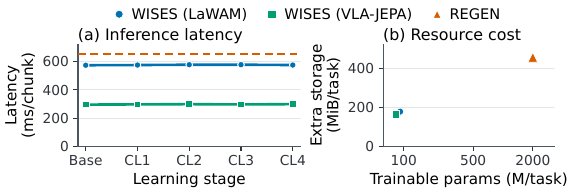}
    \vskip-0.15in
    \caption{Computational and storage costs.
    (a) Inference latency across stages.
    (b) Trainable parameters and extra storage per task.}
    \label{fig:efficiency}
    \vskip-0.22in
\end{figure}

% \noindent\textbf{Computational and storage costs.}
% A common concern with parameter isolation and expansion is the growth of inference and storage costs. Figure~\ref{fig:efficiency} examines both aspects. WISES selects skills using shared base VLM and WM features: each additional task introduces only a lightweight context-AE evaluation, while dynamics AEs are evaluated only for the top-two candidates. Consequently, inference latency remains nearly constant from Base through four incremental stages, varying by less than 4\,ms on both architectures. The additional routing computation is therefore negligible relative to backbone inference over the evaluated sequence. Each task trains parameters equivalent to approximately 3.59\% and 3.02\% of the original LaWAM and VLA-JEPA models, respectively. Excluding the shared base, the per-task storage of skill and AE weights is equivalent to approximately 3.6--3.9 uncompressed, two-view Goal trajectories, corresponding to 36--39\% of REGEN's ten-trajectory replay budget under this accounting. WISES thus supports replay-free skill expansion with manageable storage growth and nearly constant inference latency.

\noindent\textbf{Computational and storage costs.}
As the skill bank grows, WISES still uses shared base VLM features to select skills with context AEs and base WM to refine candidates. Consequently, inference latency remains nearly constant from \textit{Base} through four incremental stages. The additional routing computation is therefore nearly negligible relative to backbone inference over the evaluated sequence (Fig.~\ref{fig:efficiency}). Each new task adds trainable parameters equivalent to 3.59\% of LaWAM's original parameter count or 3.02\% of VLA-JEPA's. Excluding the shared base, the per-task storage of skill and AE weights is equivalent to approximately 3.6--3.9 uncompressed, two-view trajectories, corresponding to 36--39\% of REGEN's replay budget under this accounting. WISES thus supports skill expansion with manageable storage growth and stable inference latency.
\section{Conclusion}
\label{sec:conclusion}

We analyze forgetting and its propagation in modular world action models and propose WISES for replay-free CIL. Guided by this analysis, WISES expands task-specific parameters for context understanding and action generation while sharing a frozen world model and using its predicted dynamics to refine skill selection. Experiments demonstrate its effectiveness and applicability across architectures.
{
    \small
    \bibliographystyle{ieeenat_fullname}
    \bibliography{main}
}

% WARNING: do not forget to delete the supplementary pages from your submission 
\clearpage
\setcounter{page}{1}
\maketitlesupplementary

% WISES Appendix A, v3. Include this section after \appendix.
% Companion figure (path relative to the project root): figures/WISES_SR_Matrices.pdf
\section{Experimental Protocol and Metrics}
\label{app:protocol}

\subsection{Task Sequence and Closed-Loop Evaluation}
\label{app:task_sequence}
We train independently on LIBERO-Goal, Object, and Spatial, following the
task orders in Tables~\ref{tab:app_task_order_goal}--\ref{tab:app_task_order_spatial}. Within each suite, we
jointly learn \(T_0\)--\(T_5\) (Base), then add \(T_6\)--\(T_9\) one per
stage (CL1--CL4, Table~\ref{tab:app_eval_pools}). Each task provides all
its available demonstrations upon arrival. WISES learns each new skill
from current task data alone. Baselines follow their respective replay
budgets.

\noindent\textbf{Evaluation protocols.}
At inference, WISES selects a skill using only the current observation and
instruction. Under CL-only, we evaluate the incremental tasks learned so
far, and WISES selects among their skills. Under Grouped-Base, we also
evaluate the six base tasks and include their shared policy in skill selection.
At CL2, for example, WISES considers the task-specific AEs
for \(T_6\) and \(T_7\) under CL-only and those for \(T_0\)--\(T_7\) under
Grouped-Base. Selecting any of \(T_0\)--\(T_5\) activates the same base
weights. Because the available skills differ, we run separate rollouts
under each protocol.

\begin{table}[htbp]
  \centering
  \caption{Training stages and task AEs considered by WISES under each evaluation protocol.}
  \label{tab:app_eval_pools}
  \small
  \begin{tabular*}{\columnwidth}{@{\extracolsep{\fill}}llll@{}}
    \toprule
    Stage & Newly learned & CL-only & Grouped-Base \\
    \midrule
    Base & \(T_0\)--\(T_5\) & -- & \(T_0\)--\(T_5\) \\
    CL1  & \(T_6\) & \(T_6\) & \(T_0\)--\(T_6\) \\
    CL2  & \(T_7\) & \(T_6\)--\(T_7\) & \(T_0\)--\(T_7\) \\
    CL3  & \(T_8\) & \(T_6\)--\(T_8\) & \(T_0\)--\(T_8\) \\
    CL4  & \(T_9\) & \(T_6\)--\(T_9\) & \(T_0\)--\(T_9\) \\
    \bottomrule
  \end{tabular*}
\end{table}

\begin{table}[!htbp]
  \centering
  \caption{LIBERO-Goal tasks in training order.}
  \label{tab:app_task_order_goal}
  \label{tab:app_task_order}
  \footnotesize
  \begin{tabular}{@{}l@{\hspace{6pt}}p{\dimexpr\columnwidth-17pt\relax}@{}}
    \toprule
    ID & Instruction \\
    \midrule
    \(T_0\) & \raggedright open the middle drawer of the cabinet\tabularnewline
    \(T_1\) & \raggedright put the bowl on the stove\tabularnewline
    \(T_2\) & \raggedright put the wine bottle on top of the cabinet\tabularnewline
    \(T_3\) & \raggedright open the top drawer and put the bowl inside\tabularnewline
    \(T_4\) & \raggedright put the bowl on top of the cabinet\tabularnewline
    \(T_5\) & \raggedright push the plate to the front of the stove\tabularnewline
    \midrule
    \(T_6\) & \raggedright put the cream cheese in the bowl\tabularnewline
    \(T_7\) & \raggedright turn on the stove\tabularnewline
    \(T_8\) & \raggedright put the bowl on the plate\tabularnewline
    \(T_9\) & \raggedright put the wine bottle on the rack\tabularnewline
    \bottomrule
  \end{tabular}
\end{table}

\begin{table}[!htbp]
  \centering
  \caption{LIBERO-Object tasks in training order.}
  \label{tab:app_task_order_object}
  \footnotesize
  \begin{tabular}{@{}l@{\hspace{6pt}}p{\dimexpr\columnwidth-17pt\relax}@{}}
    \toprule
    ID & Instruction \\
    \midrule
    \(T_0\) & \raggedright pick up the \emph{alphabet soup} and place it in the basket\tabularnewline
    \(T_1\) & \raggedright pick up the \emph{cream cheese} and place it in the basket\tabularnewline
    \(T_2\) & \raggedright pick up the \emph{salad dressing} and place it in the basket\tabularnewline
    \(T_3\) & \raggedright pick up the \emph{bbq sauce} and place it in the basket\tabularnewline
    \(T_4\) & \raggedright pick up the \emph{ketchup} and place it in the basket\tabularnewline
    \(T_5\) & \raggedright pick up the \emph{tomato sauce} and place it in the basket\tabularnewline
    \midrule
    \(T_6\) & \raggedright pick up the \emph{butter} and place it in the basket\tabularnewline
    \(T_7\) & \raggedright pick up the \emph{milk} and place it in the basket\tabularnewline
    \(T_8\) & \raggedright pick up the \emph{chocolate pudding} and place it in the basket\tabularnewline
    \(T_9\) & \raggedright pick up the \emph{orange juice} and place it in the basket\tabularnewline
    \bottomrule
  \end{tabular}
\end{table}

\begin{table}[!htbp]
  \centering
  \caption{LIBERO-Spatial tasks in training order.}
  \label{tab:app_task_order_spatial}
  \footnotesize
  \begin{tabular}{@{}l@{\hspace{6pt}}p{\dimexpr\columnwidth-17pt\relax}@{}}
    \toprule
    ID & Instruction \\
    \midrule
    \(T_0\) & \raggedright pick up the black bowl \emph{between the plate and the ramekin} and place it on the plate\tabularnewline
    \(T_1\) & \raggedright pick up the black bowl \emph{next to the ramekin} and place it on the plate\tabularnewline
    \(T_2\) & \raggedright pick up the black bowl \emph{from table center} and place it on the plate\tabularnewline
    \(T_3\) & \raggedright pick up the black bowl \emph{on the cookie box} and place it on the plate\tabularnewline
    \(T_4\) & \raggedright pick up the black bowl \emph{in the top drawer of the wooden cabinet} and place it on the plate\tabularnewline
    \(T_5\) & \raggedright pick up the black bowl \emph{on the ramekin} and place it on the plate\tabularnewline
    \midrule
    \(T_6\) & \raggedright pick up the black bowl \emph{next to the cookie box} and place it on the plate\tabularnewline
    \(T_7\) & \raggedright pick up the black bowl \emph{on the stove} and place it on the plate\tabularnewline
    \(T_8\) & \raggedright pick up the black bowl \emph{next to the plate} and place it on the plate\tabularnewline
    \(T_9\) & \raggedright pick up the black bowl \emph{on the wooden cabinet} and place it on the plate\tabularnewline
    \bottomrule
  \end{tabular}
\end{table}

\noindent\textbf{Closed-loop rollouts.}
After each stage \(s\), we evaluate each task \(T_i\) in the protocol from
50 fixed LIBERO initial states, with one rollout per state. The success
rate (SR) \(R_{s,i}\) is the percentage of rollouts that reach the task
goal. For each suite and
training seed, we collect these SRs in a matrix with stages as rows and
tasks as columns (Fig.~\ref{fig:app_sr_matrices}). CL-only has 10 measured
SRs in a \(4\times4\) matrix, and Grouped-Base has 40 in a \(5\times10\)
matrix.

\par\smallskip\noindent\begin{minipage}{\columnwidth}
  \centering
  \includegraphics[width=0.96\columnwidth]{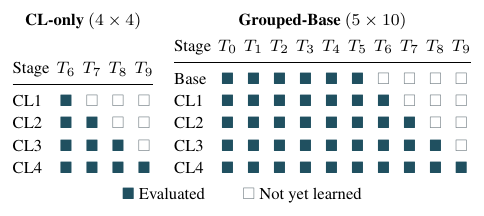}
  \captionof{figure}{Success-rate matrices for the two evaluation protocols.}
  \label{fig:app_sr_matrices}
\end{minipage}\par\smallskip

\subsection{Evaluation Metrics}
\label{app:metrics}
For WISES, we report the mean across three training seeds. For each suite and training seed, we compute forward transfer (FWT),
negative backward transfer (NBT), and area under the success-rate curve
(AUC) separately on the two matrices in Fig.~\ref{fig:app_sr_matrices}.
In either matrix, \(R_{s,i}\) is the SR (\%) on task \(T_i\) after stage
\(s\), with \(s=0\) for Base and \(s=1,\ldots,4\) for CL1--CL4. The
acquisition stage \(a_i\) is 0 for \(T_0\)--\(T_5\) and \(i-5\) for
\(T_6\)--\(T_9\).

For each task, we measure success at acquisition (FWT), the mean
subsequent drop from that SR (NBT), and the mean SR from acquisition
through CL4 (AUC).
\begin{align}
  \mathrm{FWT}_i &= R_{a_i,i}, \label{eq:app_fwt}\\
  \mathrm{NBT}_i &= R_{a_i,i}
    - \frac{1}{4-a_i}\sum_{s=a_i+1}^{4}R_{s,i},
    \quad a_i<4, \label{eq:app_nbt}\\
  \mathrm{AUC}_i &= \frac{1}{5-a_i}\sum_{s=a_i}^{4}R_{s,i}.
    \label{eq:app_auc}
\end{align}

We average these terms with equal weight per eligible task
(Table~\ref{tab:app_metric_averaging}). FWT and AUC are reported as
percentages. NBT is measured in percentage points,
with negative values indicating an average improvement after acquisition.

\begin{table}[!htbp]
  \centering
  \caption{Task averages for each evaluation protocol.}
  \label{tab:app_metric_averaging}
  \small
  \renewcommand{\arraystretch}{1.4}
  \begin{tabular*}{\columnwidth}{@{\extracolsep{\fill}}lcc@{}}
    \toprule
    Metric & CL-only & Grouped-Base \\
    \midrule
    FWT \(\uparrow\) & \(\dfrac{1}{4}\sum_{i=6}^{9}\mathrm{FWT}_i\)
                     & \(\dfrac{1}{10}\sum_{i=0}^{9}\mathrm{FWT}_i\) \\
    \addlinespace[3pt]
    NBT \(\downarrow\) & \(\dfrac{1}{3}\sum_{i=6}^{8}\mathrm{NBT}_i\)
                       & \(\dfrac{1}{9}\sum_{i=0}^{8}\mathrm{NBT}_i\) \\
    \addlinespace[3pt]
    AUC \(\uparrow\) & \(\dfrac{1}{4}\sum_{i=6}^{9}\mathrm{AUC}_i\)
                     & \(\dfrac{1}{10}\sum_{i=0}^{9}\mathrm{AUC}_i\) \\
    \bottomrule
  \end{tabular*}
\end{table}

In the CL-only matrix (Fig.~\ref{fig:app_sr_matrices}), the AUC for
\(T_6\) is the mean of its four observed SRs, and the AUC for \(T_9\)
is its single SR at CL4. Each of these tasks therefore contributes
one quarter of the overall AUC. Grouped-Base applies the same averaging
rule to its own ten task columns. Each of the six jointly trained base
tasks contributes separately, with its Base-stage SR \(R_{0,i}\) as
its acquisition value. In both protocols, \(T_9\) contributes only to
FWT and AUC because no evaluation follows its acquisition at CL4.

% Include after Appendix A in the main document's appendix.
% Citation keys follow the two author project pages (arXiv:2606.15768 and 2602.10098).
\section{Backbone Architectures and Module-wise Forgetting}
\label{app:forgetting_analysis}

\subsection{Architecture-Specific Representations and Losses}
\label{app:backbone_interfaces}

LaWAM~\cite{chen2026lawam} and VLA-JEPA~\cite{sun2026vla} both use a
vision-language model (VLM) to infer latent actions from the current images
and task instruction. These representations describe visual transitions
and condition a world model (WM) that predicts future visual features.
The prediction loss supervises the VLM in both backbones. The two differ
in how this information reaches the flow-matching action head. LaWAM
passes the predicted features to the head alongside VLM context.
VLA-JEPA conditions its head on VLM tokens shaped by the prediction
objective (Table~\ref{tab:app_backbone_interfaces}).

\noindent\textbf{LaWAM.}
A frozen DINOv3~\cite{simeoni2025dinov3} encoder maps the current image and the image at the end of
the action horizon to spatial features. During pretraining, an inverse
dynamics model (IDM) infers a continuous latent action from this pair.
A forward decoder learns to predict the horizon features from the current features
and the inferred action. During policy training, the frozen IDM supplies
distillation targets for a VLM built from the first 16 layers of Qwen3-VL.
The VLM pools and projects its latent-action query states to predict a
latent action from the current observation and instruction. During training
and inference, the decoder combines this latent action with the current
DINOv3 features to predict a latent visual subgoal. The Alternate-DiT
action head alternates attention between the VLM hidden states and the pair
of current and predicted spatial features. LaWAM stops the action-loss
gradient at the predicted
subgoal. The future-feature loss trains the decoder and supervises the VLM
queries that condition it.

\noindent\textbf{VLA-JEPA.}
Qwen3-VL-2B~\cite{bai2025qwen3} produces latent-action tokens grouped by time step. Each group
represents a transition in a video clip. A frozen V-JEPA~2~\cite{assran2025v} encoder extracts
features for each camera view. Concatenating them across views at each time
step gives a sequence of visual states. During training, a time-causal
Transformer takes the encoded states up to each step and their
corresponding latent-action tokens and predicts the next
encoded state. The prediction error supervises both the predictor and the
VLM tokens. To generate actions, the VLM appends a second set of tokens
called embodied action tokens. These tokens attend to the images,
the instruction, and the preceding latent-action tokens. At inference,
the DiT-B action head conditions on these VLM hidden states to generate
a chunk of robot commands.

\begin{table}[tbp]
  \centering
  \caption{Module connections and losses in the two backbones.}
  \label{tab:app_backbone_interfaces}
  \smallskip
  \footnotesize
  \renewcommand{\arraystretch}{1.13}
  \begin{tabular}{@{}p{.205\linewidth}@{\hspace{.025\linewidth}}%
                     p{.360\linewidth}@{\hspace{.025\linewidth}}%
                     p{.385\linewidth}@{}}
    \hline
    \raggedright\textbf{Interface} & \raggedright\textbf{LaWAM} &
      \raggedright\textbf{VLA-JEPA} \tabularnewline
    \hline
    \raggedright VLM to WM &
      \raggedright One latent action from pooled queries &
      \raggedright Time-indexed latent-action tokens \tabularnewline
    \raggedright WM target &
      \raggedright DINOv3 features at the action horizon &
      \raggedright Next V-JEPA~2 state at each temporal position \tabularnewline
    \raggedright Policy training losses &
      \raggedright Latent-action distillation, subgoal regression, and flow matching &
      \raggedright Future-state prediction and flow matching \tabularnewline
    \raggedright Action-head context &
      \raggedright VLM context, current visual features, and predicted subgoal &
      \raggedright VLM hidden states at embodied action tokens \tabularnewline
    \hline
  \end{tabular}
\end{table}

Based on these, LaWAM's action head uses both VLM context and WM-predicted future features
to generate actions, while VLA-JEPA's action head uses only VLM context.
We therefore run an additional test on LaWAM alone for forgetting analysis, keeping the Base action
head fixed and replacing one input at a time with the corresponding input
from CL4.

% Include this subsection directly in the two-column manuscript.
% The full-width tables use the booktabs package.
\subsection{Offline Analysis of Module-wise Forgetting}
\label{app:offline_interventions}

Section~\ref{sec:modular_forgetting} examines how learning new tasks changes a WAM's predictions
on tasks learned during base training. We study LaWAM and VLA-JEPA on
LIBERO-Goal and LIBERO-Object. For each model and suite, we first train
on six tasks jointly to obtain the Base checkpoint, then fine-tune the
full model on the four remaining tasks one at a time (CL1--CL4).
After stage \(m\), we give the Base and updated checkpoints the same
base task observations and instructions. We compare their VLM context
representations, WM predictions, and action-head outputs. For the WM
and action head, we test the effect of changing the inputs by giving
the Base module features from the later checkpoint. To test the effect
of changing the weights, we give the updated module the Base features.

We analyze all six base tasks for each model and suite. From each
demonstration, we sample observations at 25\%, 50\%, and 75\% of
the trajectory length. To keep the evaluation data fixed, we use
these same observations at every checkpoint for the VLM, WM, and
action head analyses
(Eqs.~\ref{eq:vlm_forgetting}--\ref{eq:action_forgetting}).

\smallskip\noindent\textbf{VLM context.}
In both models, the VLM combines the visual observation with the task
instruction to provide context for action generation. To track how this
context changes during CIL, we extract the hidden states of LaWAM's
eight latent-action queries before pooling. In VLA-JEPA, we extract
the hidden states of the time-indexed action tokens that condition the WM. We encode each sampled base-task observation \(o_{\mathrm{base}}\)
together with its original instruction \(\ell^+\). The Base VLM gives
\(z_{\mathrm{base}}^+\), and the VLM after incremental task \(m\) gives
\(z_m^+\) for the same pair. We compute \(d(z_m^+,z_{\mathrm{base}}^+)\)
as the mean cosine distance between tokens at matching positions.
Averaging these distances with equal weight per base task gives the
context drift \(D_m\) in Eq.~\ref{eq:vlm_forgetting}.

\(D_m\) measures how far the context moves. Contexts for different
instructions can shift together and remain well separated, so we also
measure instruction-gap retention \(R_m\). Keeping \(o_{\mathrm{base}}\)
fixed, we run the Base VLM once with \(\ell^+\) and once with an
instruction \(\ell^-\) from an incremental task. The distance between
the two contexts, \(d(z_{\mathrm{base}}^+,z_{\mathrm{base}}^-)\), is
the denominator of \(R_m\). We repeat both passes with the stage-\(m\)
VLM on the same observation and instruction pair to obtain the numerator
\(d(z_m^+,z_m^-)\). For each observation and each of the four
incremental-task instructions, we divide the stage-\(m\) gap by its
Base value, then average these ratios. A value below one means the
instruction gap has narrowed on average relative to Base.
Fig.~\ref{fig:forgetting_analysis} (a,b) shows \(D_m\) and \(R_m\),
respectively.

\smallskip\noindent\textbf{World prediction.}
The preceding analysis measures VLM context drift for a fixed observation
and instruction. How much do the predictions of a fixed WM change when
it receives the updated latent-action condition from the VLM? Given the
original condition, can the updated WM still predict future states
accurately on base tasks?

For each sampled base task observation and its original instruction
\(\ell^+\), the Base VLM produces the latent-action condition
\(c_{\mathrm{base}}\), and the VLM after incremental task \(m\) produces
\(c_m\). Both checkpoints use the same WM input format, so either
predictor can use either condition. We hold the observed visual states
and the recorded future targets fixed across comparisons. In LaWAM,
the inverse-dynamics teacher supervises latent-action learning during
training. At evaluation, the VLM at each checkpoint infers its latent
action from the current observation and instruction. We use the recorded
frame at the end of the action horizon only to extract the DINOv3 target
features. In VLA-JEPA, the WM uses the recorded visual history at each
step to predict the next V-JEPA~2 features. We evaluate all next-step
predictions in the clip together.

We first run the Base predictor \(W_{\mathrm{base}}\) with
\(c_{\mathrm{base}}\) to obtain the reference error \(e_{\mathrm{base}}\).
For \emph{Condition}, we give \(c_m\) to the same Base predictor,
yielding \(e_{\mathrm{base},m}\). The difference from the reference
measures the effect of changing the upstream VLM condition. For
\emph{Predictor}, we give \(c_{\mathrm{base}}\) to the updated predictor
\(W_m\), yielding \(e_{m,\mathrm{base}}\). Since both predictors receive
identical inputs, the difference from the reference measures the effect
of updating the WM weights. For \emph{Both}, we give \(c_m\) to \(W_m\)
to obtain the updated model's prediction error \(e_{m,m}\).

For each combination, we divide the \(L_2\) distance between the
predicted and target features by the \(L_2\) norm of the target.
We average first over sampled observations within each demonstration,
then over demonstrations within each task, and finally over the six base tasks. Following Eq.~\ref{eq:wm_forgetting}, we subtract
\(e_{\mathrm{base}}\) from each mean error and divide the difference by
\(e_{\mathrm{base}}\). Fig.~\ref{fig:forgetting_analysis} (c) shows
the resulting percentage increases for the three comparisons at CL4.

Of the two backbones, only LaWAM feeds the WM's predicted future features
directly to its action head. To test whether changes in these predictions
affect action generation, we keep the Base action head and current visual
features fixed. Starting from the Base inputs, we replace only the
predicted future features (\emph{Future}), only the VLM context passed
directly to the head (\emph{Context}), or both (\emph{Both}) with their
CL4 counterparts. For each recorded action chunk, we use the same
noise sample and flow timestep across conditions to measure the action
head's flow-matching error (Fig.~\ref{fig:forgetting_analysis} (d)).

\smallskip\noindent\textbf{Action prediction.}
In Fig.~\ref{fig:forgetting_analysis} (d), we keep LaWAM's Base action
head fixed and swap the VLM context (\emph{Context}) and WM-predicted
future features (\emph{Future}) separately. Here we treat the upstream
features from checkpoint \(j\) as one set of inputs \(u_j\). We vary
these inputs while holding the Base head fixed, then hold the Base
inputs fixed to isolate the effect of updating the head. For LaWAM,
\emph{Both} in panel~(d) corresponds to \emph{Inputs only} at CL4 in
panel~(e). In both cases, the Base head receives the CL4 VLM context
and CL4 WM predictions, with the current visual features fixed. For
VLA-JEPA, we swap the VLM hidden states at the embodied action tokens
and keep the recorded robot state fixed.

For each sampled observation, we normalize the recorded action chunk
as in training. All comparisons use the same noise sample and flow
timestep, so the noisy action chunk and target velocity are identical.
In Eq.~\ref{eq:action_forgetting}, \(E_{ij}\) is the mean squared
error between the target velocity and the flow velocity predicted by
head \(A_i\) with inputs \(u_j\). We use
\(E_{\mathrm{base},\mathrm{base}}\) as the reference. Replacing only
the inputs with \(u_m\) gives \(E_{\mathrm{base},m}\)
(\emph{Inputs only}). Replacing only the head with \(A_m\) gives
\(E_{m,\mathrm{base}}\) (\emph{Head only}). Using \(A_m\) with \(u_m\)
gives \(E_{m,m}\) (\emph{Both}), the stage-\(m\) model's action
prediction error on the base tasks. Fig.~\ref{fig:forgetting_analysis} (e,f)
shows these errors across incremental stages for LaWAM and VLA-JEPA.

\subsection{Closed-Loop Evaluation of Module Substitutions}
\label{app:closed_loop_substitutions}

In Appendix~\ref{app:offline_interventions}, we use fixed base task
demonstrations to measure VLM context drift and to test how changing
upstream inputs or module weights affected the WM's future prediction
error and the action head's flow-matching error. To relate these
offline changes to task success, we run the robot on the original
LIBERO tasks with different combinations of Base and CL4 modules.
For each backbone and suite, \emph{Base} in
Table~\ref{tab:closed_loop_swaps} is the policy trained jointly on the
six base tasks. \emph{Full CL4} is that policy after fine-tuning on
four new tasks in sequence. For each remaining column, we replace
only the indicated Base modules with their CL4 counterparts.

In LaWAM, when we replace only the WM, the Base VLM supplies context
to the Base action head and conditions the CL4 WM. The head uses the
future features predicted by that WM. When we replace only the VLM,
the CL4 VLM supplies context to the Base head and conditions the Base
WM. For \emph{Head}, we pair the CL4 action head with
the Base VLM and WM. In VLA-JEPA, the action head takes the VLM hidden states at the embodied action tokens as inputs. This action path bypasses the WM predictor, so \emph{WM} is equivalent to \emph{Base}
and \emph{VLM+WM} is equivalent to \emph{VLM} for action generation.
The dashes in Table~\ref{tab:closed_loop_swaps} mark these two cases.

We evaluate each configuration on the six base tasks in each of
LIBERO-Goal and LIBERO-Object. For each backbone and task, all
configurations use the same 50 initial states, with one rollout per
state. Each policy executes its own actions and uses the resulting
observations to choose subsequent actions. We compute the success
rate for each task and average the six rates with equal weight.
For both backbones on both suites, replacing either the VLM alone
or the action head alone reduces success by at least 32 percentage
points relative to Base. Replacing only LaWAM's WM lowers success
from 95.33\% to 94.67\% on Goal and from 99.33\% to 98.33\% on
Object.

\section{Validation of the Frozen Base World Model}
\label{app:wm_validation}

\subsection{Prediction Supervision During New-Task Learning}
\label{app:wm_supervision}

WISES freezes the WM after base training and adapts only the VLM and
action head to new tasks. To test whether these two modules provide
sufficient plasticity, we retain WM prediction supervision during
training and measure closed-loop success on each task immediately after
learning it. We then test whether the WM's prediction loss helps the VLM
adapt by comparing new task success with and without this supervision,
using the same frozen Base WM in both settings.

We evaluate LaWAM and VLA-JEPA on LIBERO-Goal and LIBERO-Object. For
each backbone and suite, both runs start from the same Base checkpoint
obtained by joint training on six tasks. The runs follow the same
sequence of four incremental tasks (CL1--CL4). At each stage, training
continues from the run's own preceding checkpoint for 2,000 optimization
steps using only demonstrations of the current task. With prediction supervision (\emph{w/ loss}), the VLM encodes the
observation and task instruction into a context representation. The WM
uses this context and the observed visual features to predict future
features. Gradients from the prediction loss pass through the
frozen WM to update the VLM parameters that produce the context.

In LaWAM, we compute the mean squared error between the WM prediction
and the visual features of the final frame in the demonstration clip. Without prediction
supervision (\emph{w/o loss}), we set the weights of the future
feature prediction loss to zero.
The WM still predicts future features and passes them to the action head. In VLA-JEPA, the WM uses the observed visual history to predict the
features at the next time step. We compute the mean absolute error
(\(L_1\)) between the predicted and target features. In the
\emph{w/o loss} setting, we set the weight of this term to zero and
train with the action loss.

At the end of each stage, we evaluate the final checkpoint in 50
closed-loop rollouts on the task just learned. For each backbone, suite, and
supervision setting, \emph{New task SR} in the left half of
Table~\ref{tab:wm_validation} is the unweighted mean of the four
stage-specific success rates. These results indicate that adapting the VLM and action head provides sufficient plasticity for learning new tasks, while the frozen WM offers effective guidance through prediction supervision.

\subsection{Future Prediction with Pretrained and Base World Models}
\label{app:wm_prediction}
We further examine future prediction errors to assess whether world
knowledge acquired during base training remains useful for new tasks.
We compare two sets of WM weights. The Base WM is frozen after joint
training on the six base tasks. The Pretrained WM is the original world
model pretrained on large-scale video data before base task adaptation.

We use the same backbones, task suites, and training setting with
prediction supervision as in Appendix~\ref{app:wm_supervision}.
At the end of each incremental stage (CL1--CL4), the adapted VLM
encodes demonstration observations and instructions from the current
task to produce the WM conditions. We feed identical conditions and
observed visual features to both WMs and evaluate their predictions
against the same future feature targets from the demonstrations.
Only the WM predictor weights differ between the two evaluations,
so the error comparison isolates the effect of the predictor. We compute errors using each backbone's native prediction protocol. \emph{Native error} in the right half of
Table~\ref{tab:wm_validation} summarizes prediction errors across
the four incremental tasks.

The Base WM achieves lower prediction errors on every incremental
task, indicating that the predictive knowledge acquired during base
training remains useful after the VLM adapts to new tasks.
Together with the success rate gains from prediction supervision in
Appendix~\ref{app:wm_supervision}, these results support freezing and
reusing the Base WM to guide subsequent task learning.

\section{WISES Algorithms and Implementation}
\label{app:algorithm}

\subsection{Incremental Skill Learning}
\label{app:algorithm_training}

For each incremental task \(m\), WISES allocates independent VLM and
action head parameters to form a skill,
\(\phi_m=(\phi_m^{\mathrm{VLM}},\phi_m^{\mathrm{AH}})\).
Each skill starts from the same Base model and shares the frozen WM.

Within the VLM's language component, we apply LoRA with rank 32 to
the attention projections (q, k, v, o) and feed-forward projections
(gate, up, down). Each LoRA branch uses two low-rank matrices to
produce a residual that is added to the original linear layer's output.
The task adapts its observation and instruction representations by
updating its own LoRA parameters while keeping the original VLM
parameters frozen.

Both backbones use an action head with 16 Transformer blocks.
For each task, we create private copies of the final four blocks,
initialize them with the Base weights, and fully fine-tune them.
The first 12 blocks share frozen Base weights, with nonlinear adapters
added to their attention and feed-forward branches. These adapters
project the input to 128 dimensions, apply ReLU, and project it back
to the original dimension. The resulting residual is added to the
corresponding branch's output. We also add conditioning adapters at
the VLM conditioning interface and in the conditioning projections of
the adaptive normalization layers. These adapters also use a bottleneck
width of 128 to adjust how the action head receives and uses conditioning
information. We zero-initialize the output layers of both adapter types,
so the added branches initially produce zero residuals. The task's VLM LoRA parameters, four private action head blocks,
and both adapter types together constitute its trainable skill
parameters. We optimize them using only demonstrations of the current
task. After learning, we save and freeze these parameters. Subsequent
tasks receive their own independent skills, preserving the previous policies.

% Required packages: amsmath, amssymb, algorithm, algpseudocode.

\begin{algorithm}[t]
\caption{WISES Skill and Selector Training}
\label{alg:wises_training}
\small
\begin{algorithmic}[1]
\Require Trained Base model $\theta^{\mathrm{base}}$;
Base task set $\mathcal I_0$ and its data;
a stream of incremental task datasets
\Ensure Incremental skills and $(C_i,D_i,F_i)$ for each task
\State Freeze the shared Base parameters
\State Process Base tasks first, then incremental tasks as they arrive
\For{each task $i$ with data $\mathcal D_i$}
    \If{$i\notin\mathcal I_0$}
        \State Initialize private skill parameters $\phi_i$ from Base
        \State Optimize only $\phi_i$ on $\mathcal D_i$ using the native objective
        \State Save and freeze $\phi_i$
    \EndIf
    \State Extract $z_t,c_t,h_t$ from $\mathcal D_i$ using frozen Base components
    \State $\Delta\hat h_t\gets W^{\mathrm{base}}(h_t,c_t)-h_t$
    \State $\bar z_t\gets N(z_t)$,
    $\bar h_t\gets N(h_t)$,
    $\bar\delta_t\gets N(\Delta\hat h_t)$
    \State Train $C_i$ to minimize
    $\operatorname{MSE}(C_i(\bar z_t),\bar z_t)$
    \State Train $D_i$ to minimize
    $\operatorname{MSE}(D_i(\bar h_t,\bar\delta_t),\bar\delta_t)$
    \State Compute per-sample errors of the trained $D_i$ on its training features
    \State Construct empirical CDF $F_i$ from these errors
    \State Save $C_i,D_i,F_i$ and keep them fixed
\EndFor
\end{algorithmic}
\end{algorithm}

\begin{algorithm}[t]
\caption{WISES Skill Selection and Action Generation}
\label{alg:wises_inference}
\small
\begin{algorithmic}[1]
\Require Current observation and instruction;
eligible tasks $\mathcal I_m$ and Base tasks $\mathcal I_0$;
Base model, saved skills, and $(C_i,D_i,F_i)$;
$K=2$, $q_0=0.90$, $\alpha=0.20$
\Ensure Action chunk
\State Extract $z_t,c_t$ using Base; $\bar z_t\gets N(z_t)$
\For{$i\in\mathcal I_m$}
    \State $e_i^{\mathrm{ctx}}\gets
    \operatorname{MSE}(C_i(\bar z_t),\bar z_t)$
\EndFor
\State $\mathcal C_t\gets$ the $\min(K,|\mathcal I_m|)$ candidates
with the lowest context errors
\If{$|\mathcal C_t|=1$}
    \State $\hat k\gets$ the only candidate in $\mathcal C_t$
\Else
    \State Extract the current visual state $h_t$ using Base
    \State $\Delta\hat h_t\gets W^{\mathrm{base}}(h_t,c_t)-h_t$
    \Statex \hspace{\algorithmicindent}\textit{All candidates share this prediction.}
    \State $\bar h_t\gets N(h_t)$,
    $\bar\delta_t\gets N(\Delta\hat h_t)$
    \For{$k\in\mathcal C_t$}
        \State $e_k^{\mathrm{dyn}}\gets
        \operatorname{MSE}(D_k(\bar h_t,\bar\delta_t),\bar\delta_t)$
        \State $q_k\gets F_k(e_k^{\mathrm{dyn}})$
        \State $u_k\gets\max(0,q_k-q_0)/(1-q_0)$
        \State $s_k\gets e_k^{\mathrm{ctx}}(1+\alpha u_k)$
    \EndFor
    \State $\hat k\gets\arg\min_{k\in\mathcal C_t}s_k$
\EndIf
\If{$\hat k\in\mathcal I_0$}
    \State Use the Base policy
\Else
    \State Activate $\phi_{\hat k}$ on the Base model
\EndIf
\State Run the selected policy's native forward pass on the current observation and instruction
\State \Return The generated action chunk
\end{algorithmic}
\end{algorithm}

\subsection{Skill Selection and Action Generation}
\label{app:algorithm_2}

For each task $i$, WISES trains a Context AE $C_i$ and a
Dynamics AE $D_i$ to measure how well the current input matches
the task's training features. Both AEs use features extracted
by the frozen Base components, and the same feature extraction
process is used at inference.

\noindent\textbf{Context AE.}
The Context AE takes the Base VLM context $z_t$ defined in the
main text. We apply LayerNorm along the feature dimension of each
context token to obtain $\bar z_t=N(z_t)$, then independently
reconstruct each token using a shared bottleneck MLP.
The MLP consists of a linear projection from $2048$ to $128$
dimensions, a GELU activation, and a linear projection back to
$2048$ dimensions. It is trained to reconstruct the normalized
context. Averaging the squared error over all tokens and feature
dimensions gives
\begin{equation*}
e_i^{\mathrm{ctx}}
=
\operatorname{MSE}\!\left(C_i(\bar z_t),\bar z_t\right).
\end{equation*}
A lower error indicates that the current context better matches
the feature distribution learned from task $i$.

\noindent\textbf{Dynamics AE.}
The Dynamics AE uses the current visual state $h_t$ and the
state change predicted by the frozen WM,
\begin{equation*}
\Delta\hat h_t
=
W^{\mathrm{base}}(h_t,c_t)-h_t,
\end{equation*}
where $c_t$ is the latent-action condition derived from the
Base VLM context. We apply LayerNorm separately to each token
of $h_t$ and $\Delta\hat h_t$, obtaining
$\bar h_t=N(h_t)$ and $\bar\delta_t=N(\Delta\hat h_t)$.
The normalized features are concatenated along the feature
dimension at each spatial location. A linear layer projects
the concatenated features to $128$ dimensions. We then add
learnable positional embeddings and pass the tokens through
a two-layer Transformer encoder. Each layer has four attention
heads and a feed-forward network with hidden dimension $512$.
A final linear layer maps the output back to the visual feature
dimension to reconstruct $\bar\delta_t$. The current state thus conditions the reconstruction of the
predicted change. The dynamics reconstruction error is
\begin{equation*}
e_i^{\mathrm{dyn}}
=
\operatorname{MSE}\!\left(
D_i(\bar h_t,\bar\delta_t),\bar\delta_t
\right),
\end{equation*}
again averaged over all tokens and feature dimensions.
It measures how well the predicted change matches the dynamics
patterns learned from task $i$.

\noindent\textbf{AE training and calibration.}
Each AE is trained only on data from its corresponding task.
After training the Dynamics AE, we recompute its per-sample
reconstruction errors on its training features and construct
an empirical cumulative distribution function (CDF) $F_i$.
At inference, $F_i(e_i^{\mathrm{dyn}})$ gives the percentile
of the current error within that task's training error
distribution. This value is used in the tail penalty defined
in the main text, reducing the effect of differences in error
scales across tasks. After each task, $C_i$, $D_i$, and $F_i$
are saved and kept fixed. Each Base task also has its own pair
of AEs and CDF, while all Base tasks share the same Base policy
for action generation.

\noindent\textbf{Training and inference.}
Algorithm~\ref{alg:wises_training} summarizes skill learning,
AE training, and error calibration, starting from a trained
Base model. Algorithm~\ref{alg:wises_inference} describes skill
selection and action generation from the current observation
and instruction. Context reconstruction errors first identify
the Top-$K$ candidates. When multiple candidates remain,
they share one Base WM prediction, and their Dynamics AEs
and CDFs are used to refine the selection. After selection, we activate the corresponding skill and run
the native policy forward pass on the current observation and
instruction to generate an action chunk. If a Base task is
selected, we use the Base policy.

\begin{table}[t]
  \centering
  \caption{Comparison using RIFAR's evaluation metrics.}
  \label{tab:rifar_comparison}
  \small
  \setlength{\tabcolsep}{5pt}
  \renewcommand{\arraystretch}{1.05}
  \begin{tabular*}{\columnwidth}{@{\extracolsep{\fill}}lccc@{}}
    \toprule
    Method & FWT$\uparrow$ & NBT$\downarrow$ & AUC$\uparrow$ \\
    \midrule
    \multicolumn{4}{c}{\textit{LIBERO-Goal}} \\
    \addlinespace[2pt]
    RIFAR & 95.20 & 7.45 & 90.97 \\
    WISES & \textbf{95.33} & \textbf{3.02} & \textbf{92.59} \\
    % \midrule
    % \multicolumn{4}{c}{\textit{LIBERO-Spatial}} \\
    % \addlinespace[2pt]
    % RIFAR & \textbf{92.67} & 7.96 & 88.62 \\
    % WISES & 90.67 & \textbf{2.41} & \textbf{89.55} \\
    \bottomrule
  \end{tabular*}
\end{table}

\section{Training Configurations and Hyperparameters}
\label{app:implementation}

\subsection{WISES Hyperparameters}
\label{app:wises_hyperparameters}

For both LaWAM and VLA-JEPA, we initialize from their original
pretrained checkpoints and jointly train on the six Base tasks
for $10{,}000$ optimization steps. Each incremental skill is
then trained for $2{,}000$ steps, and its Context AE and
Dynamics AE are each trained for $1{,}000$ steps.
Each incremental stage uses only data from the current task.
Skill training follows the native training objective of the
corresponding backbone.

We use AdamW with cosine learning rate decay for all training.
During the Base stage, LaWAM uses a peak learning rate of
$10^{-4}$ for its VLM, WM, and action head.
VLA-JEPA uses $10^{-5}$ for its VLM and WM, and $10^{-4}$
for its action head. During incremental learning, the
task-specific parameters of both backbones use a peak
learning rate of $10^{-4}$. The peak learning rate is
$3\times10^{-4}$ for both the Context AE and Dynamics AE.

The effective batch sizes for Base and incremental skill
training are $256$ for LaWAM and $64$ for VLA-JEPA.
Both backbones use an effective batch size of $256$ for
AE training. Here, the effective batch size denotes the
total number of samples used in one optimizer update,
accounting for distributed training and gradient accumulation. For skill selection, we fix $K=2$, $q_0=0.90$, and
$\alpha=0.20$ across all suites and incremental stages. WISES results in the main text are averaged over three
random seeds. Our seeds are 2026, 2027, and 2028.

\subsection{Baseline Configurations and Replay Budgets}
\label{app:baseline_configs}

For baselines that we retrain, we use their publicly released
implementations and original hyperparameter configurations. For REGEN, we directly use the
stage-specific checkpoints released by the authors.
These checkpoints follow the same training protocol as ours,
including six Base tasks, four sequentially introduced
incremental tasks, $10{,}000$ Base training steps, and
$2{,}000$ steps per incremental stage.
We evaluate these checkpoints using the same CL-only and
Grouped-Base evaluation procedures. Replay budgets are specified as the number of trajectories
per previous task. ER and LOTUS use five demonstration trajectories per previous task for replay. MLR-IFA builds its latent replay buffer from five demonstrations per previous task. REGEN uses up to ten
generated pseudo-trajectories per previous task.
SeqFT, EWC, SeqLoRA, and CLARE do not use replay data. WISES likewise uses neither real nor generated
replay data.

\section{More Experimental Results}
\label{app:rifar}

\subsection{Comparison Under the RIFAR Protocol}
\label{app:rifar_detail}

RIFAR~\cite{song2026rifar} and R$^2$-WAM~\cite{fang2026data} are concurrent
studies on CIL in WAMs that use generated trajectories
to replay previous tasks.
We compare WISES with the results reported in the RIFAR paper,
using its metric definitions.
Specifically, the mean success rate over the six base tasks forms
one evaluation unit, yielding five task groups together with the four
incremental tasks.
We follow RIFAR's definitions of FWT, normalized NBT, and AUC.
This aligns the metric computation, while the methods retain their
respective backbones and training configurations.

\begin{table}[t]
    \centering
    \caption{
    Sensitivity to selection hyperparameters on LaWAM.
    We report final SRs (\%) at CL4, averaged equally
    over all ten tasks in each suite.
    Mean averages Goal and Object.
    Each sweep varies one parameter while fixing the others
    to their defaults ($\dagger$).
    }
    \vskip-0.1in
    \label{tab:selection_sensitivity}
    \footnotesize
    \setlength{\tabcolsep}{3pt}
    \renewcommand{\arraystretch}{1.02}
    \begin{tabular*}{\columnwidth}
        {@{\extracolsep{\fill}}lcccc@{}}
        \toprule
        Parameter & Value & Goal & Object & Mean \\
        \midrule
        \multirow{3}{*}{$K$}
        & $2^{\dagger}$
        & \textbf{93.73} & \textbf{88.27} & \textbf{91.00} \\
        & $3$
        & 92.80 & 87.80 & 90.30 \\
        & $4$
        & 91.00 & 87.40 & 89.20 \\
        \midrule
        \multirow{4}{*}{$q_0$}
        & $0.80$
        & 91.00 & \textbf{89.20} & 90.10 \\
        & $0.85$
        & 92.80 & 89.00 & 90.90 \\
        & $0.90^{\dagger}$
        & 93.73 & 88.27 & \textbf{91.00} \\
        & $0.95$
        & \textbf{94.40} & 87.60 & \textbf{91.00} \\
        \midrule
        \multirow{4}{*}{$\alpha$}
        & $0$ (Context-only)
        & 90.60 & 87.20 & 88.90 \\
        & $0.10$
        & 93.40 & 87.80 & 90.60 \\
        & $0.20^{\dagger}$
        & \textbf{93.73} & 88.27 & \textbf{91.00} \\
        & $0.40$
        & 93.00 & \textbf{88.80} & 90.90 \\
        \bottomrule
    \end{tabular*}
    \vskip-0.1in
\end{table}

As shown in Table~\ref{tab:rifar_comparison}, WISES achieves higher
AUC and lower NBT on LIBERO-Goal.
Its FWT is comparable to RIFAR's, while AUC increases
by 1.62 percentage points and NBT decreases by 4.43 points.
These results show that WISES remains competitive under this
evaluation convention and retains capabilities effectively
without replay.

Both RIFAR and R$^2$-WAM construct synthetic replay data for previous
tasks, although their generation and storage procedures differ.
For each historical task, RIFAR retains visual observations and
proprioceptive states from the first 16 time steps of 20 real
demonstrations as generation conditions.
Two samples are drawn from each prefix, giving 40 trajectory
generation attempts per task.
After reliability screening, each of the two training phases uses
ten trajectories per historical task; the second phase reselects
trajectories from the same screened pool based on action drift.
Under its default setting, R$^2$-WAM generates 40 candidate rollouts
per learned task from the task instruction alone and retains 20
after completion-aware truncation and physical-consistency filtering.
These rollouts are generated once and cached for reuse in all later
stages, resulting in a replay buffer that grows with the number of
learned tasks.

In contrast, WISES stores neither real historical samples nor
demonstration prefixes, and does not generate, store, or train on
synthetic replay trajectories.
It therefore avoids the associated data retention, trajectory
generation and filtering, and replay training costs.

\subsection{Sensitivity to Selection Hyperparameters}
\label{app:selection_sensitivity}

WISES uses a single set of selection hyperparameters across all
tasks and benchmark suites, without task-specific tuning.
Table~\ref{tab:selection_sensitivity} shows that WISES maintains
consistently strong performance across the tested configurations,
with relatively modest overall variation. Although the preferred
parameter values differ between suites, the shared default
configuration performs well on both, supporting its use for skill selection without extensive hyperparameter tuning.

\end{document}